\documentclass[10pt]{article}
\usepackage[preprint]{tmlr}

\usepackage{amsmath,amsfonts,bm}

\def\eqref#1{equation~\ref{#1}}

\def\1{\bm{1}}

\DeclareMathAlphabet{\mathsfit}{\encodingdefault}{\sfdefault}{m}{sl}
\SetMathAlphabet{\mathsfit}{bold}{\encodingdefault}{\sfdefault}{bx}{n}

\usepackage{graphicx}
\usepackage{amssymb}
\usepackage{booktabs}
\usepackage{float}
\usepackage[table]{xcolor}
\usepackage{multirow}
\usepackage{tcolorbox}
\tcbuselibrary{breakable}
\usepackage{hyperref}
\usepackage{url}
\newcommand{\PaperTitle}{A Recursive Self-Improving Harness for Training-Free Generalist Navigation}
\hypersetup{hidelinks,pdfauthor={Zeyu Jiang, Yufei Zhang, Changqing Zhou, Changhao Chen},pdftitle={\PaperTitle}}

\definecolor{supervisedbg}{HTML}{EDF3FC}  
\definecolor{trainingfreebg}{HTML}{FFF4E8} 
\definecolor{oursbg}{HTML}{E9EBEF}        
\definecolor{rsipurple}{HTML}{7030A0}
\definecolor{rsigreen}{HTML}{13501B}

\title{\raggedright\PaperTitle}
\author{%
  \name Zeyu Jiang \email zjiang122@connect.hkust-gz.edu.cn \\
  \addr The Hong Kong University of Science and Technology (Guangzhou)
  \AND
  \name Yufei Zhang \email yzhang957@connect.hkust-gz.edu.cn \\
  \addr The Hong Kong University of Science and Technology (Guangzhou)
  \AND
  \name Changqing Zhou \email czhou149@connect.hkust-gz.edu.cn \\
  \addr The Hong Kong University of Science and Technology (Guangzhou)
  \AND
  \name Changhao Chen\thanks{Corresponding author.} \email changhaochen@hkust-gz.edu.cn \\
  \addr The Hong Kong University of Science and Technology (Guangzhou) \\
  \addr The Hong Kong University of Science and Technology
}

\begin{document}
\setcounter{footnote}{1}
\maketitle

\begin{NoHyper}
\renewcommand{\thefootnote}{}
\footnotetext{\hyphenpenalty=10000\relax
\textbf{AI use statement.} We used generative AI tools to assist with English-language editing, including improving the manuscript's grammar, clarity, and readability. The tools were not used to formulate research hypotheses, design the research methodology or experiments, or interpret the experimental results. All AI-assisted revisions were reviewed and verified by the authors. The authors take full responsibility for the content of this paper.}
\end{NoHyper}

\begin{abstract}
Generalist embodied navigation requires agents to adapt their behavior as task objectives, spatial contexts, and environmental conditions evolve. While recent agentic navigation methods leverage pretrained vision-language models (VLMs) for flexible reasoning, they remain largely task-specific and lack mechanisms for reusing experience across tasks and environments. We introduce RING-Nav, a recursive self-improving (RSI) harness for training-free generalist navigation. RING-Nav maintains a contextualized navigation state (CNS) that unifies task progress, spatial evidence, episodic memory, and tool feedback, enabling a frozen VLM to dynamically orchestrate shared navigation tools. To support continuous improvement across episodes, an RSI experience graph (RSI-EG) records contextualized tool transitions and their outcomes, retrieves relevant past experience, and guides subsequent tool decisions without updating model parameters. RING-Nav thus unifies spatially grounded tool orchestration (SGTO) with experience-driven self-improvement, enabling a single navigation agent to adapt across diverse tasks and environments. Extensive experiments show that RING-Nav achieves higher success rates than representative baselines across both single-task and heterogeneous multi-stage navigation.
\end{abstract}

\section{Introduction}
\label{introduction}

Generalist navigation is a fundamental capability of open-world embodied agents: agents need to autonomously perform heterogeneous tasks within a physical space, such as understanding, perception, planning, exploration, and interaction~\citep{gao2024vision,wang2026comprehensive,xiong2025sensing}.  Unlike task-specific navigation, where the objective and execution strategy are largely fixed, open-world agents must adapt their behavior as {task objectives, spatial contexts, and environmental conditions} change over time.
Existing approaches either rely on large-scale end-to-end training~\citep{zhang2024uni,zhang2026embodied,xue2026omninav,zhu2025move} or training-free modular systems~\citep{yin2025unigoal,pmlr-v270-long25b}. The former provides strong task integration but incurs substantial training and adaptation costs, whereas the latter offers greater flexibility and zero-shot generalization but is susceptible to accumulated errors from independently designed modules.

An emerging alternative is to equip pretrained VLMs with an \emph{agentic harness}~\citep{mokaria2026a}, an external layer that augments the model with planning~\citep{yao2023react,wang2023describe}, memory~\citep{park2023generative}, skills~\citep{wang2024voyager}, and feedback~\citep{shinn2023reflexion,madaan2023self}. Beyond manually designed harnesses, recursive self-improving (RSI) has recently emerged as a paradigm for autonomously refining agent behavior and tool orchestration~\citep{gao2026selfevolving}, with promising results in reasoning, coding, and multimodal tasks~\citep{yin2025godel,zhang2025aflow,liu2026agent0vl}. Recent studies have extended agentic harnesses to visual navigation~\citep{Dai_2026_CVPR,xin2026agentvln}, but primarily focus on individual tasks.

This limitation becomes particularly pronounced in heterogeneous embodied navigation, where tool decisions must adapt to partial, evolving spatial observations and changing task objectives. For example, finding an unseen object may require exploration, whereas approaching a localized target calls for goal-directed navigation. These decisions are also temporally coupled, as earlier actions alter subsequent spatial context and available information, while similar situations may recur across tasks and environments. Thus, generalist navigation requires {spatially grounded tool orchestration that can reuse experience across episodes}. This raises a central question: 

\emph{How can an embodied agent continuously improve its tool decisions across heterogeneous tasks and environments without retraining the underlying model?}

\begin{figure}[t]
    \centering
    \includegraphics[width=\linewidth]{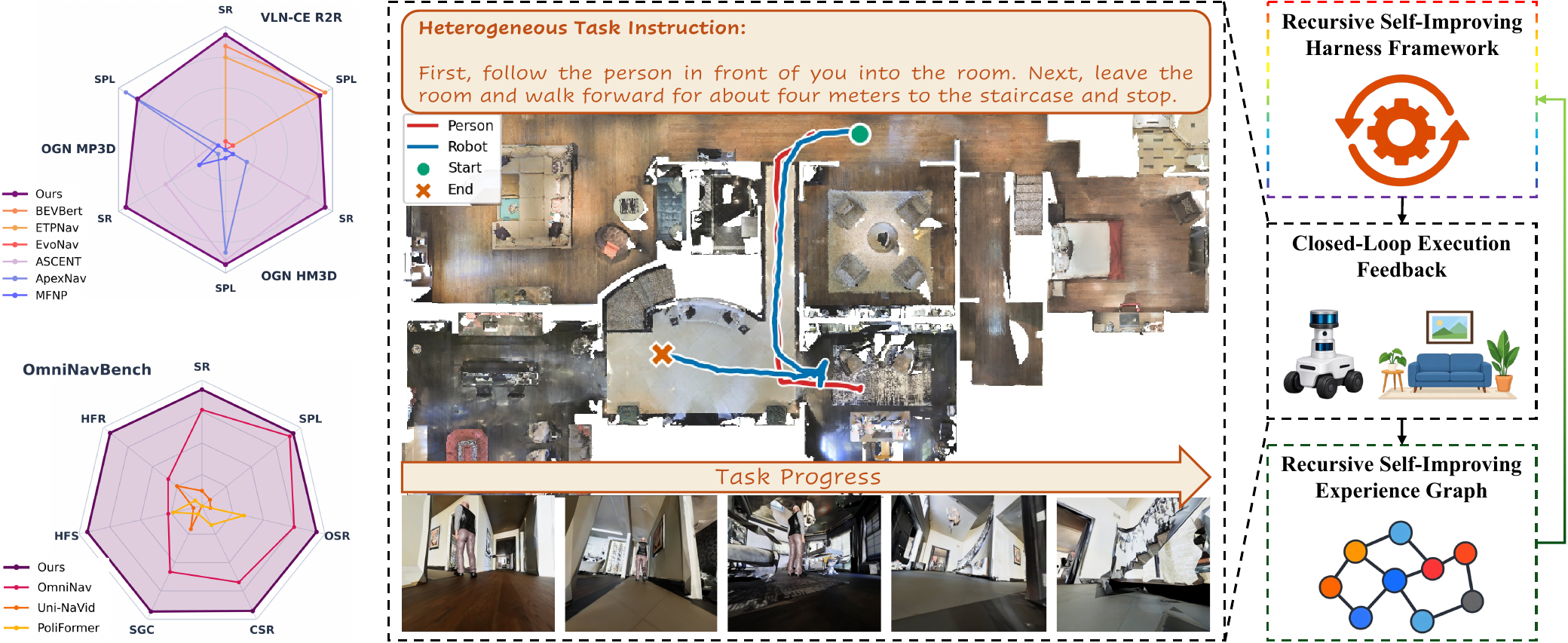}
    \caption{RING-Nav is a recursive self-improving harness for training-free heterogeneous generalist navigation. The framework executes heterogeneous instructions by updating the navigation context with execution feedback and leveraging cross-episode experience from the recursive self-improving experience graph to guide subsequent tool decisions. RING-Nav achieves strong performance across VLN-CE, OGN, and OmniNavBench.}
    \label{fig:teaser}
\end{figure}

To address this question, we propose \textbf{RING-Nav}, an \textbf{R}S\textbf{I} har\textbf{N}ess for training-free heterogeneous \textbf{G}eneralist \textbf{Nav}igation. We define RSI at the harness level as cumulative improvement arising from feedback between an agent's evolving experience and the decisions that generate subsequent experience.~\citep{cheng2026specforge} RING-Nav represents the evolving task, spatial, and execution context as a \emph{contextualized navigation state} (CNS), which conditions the dynamic composition of navigation tools for objectives including instruction following, exploration, object search, and human interaction. To enable continual improvement, we introduce a cross-episode \emph{recursive self-improving experience graph} (RSI-EG), which records tool transitions, their task and spatial contexts, and execution outcomes. During RSI-EG development, the experience graph guides tool decisions and is updated from their execution outcomes. The updated experience graph then guides subsequent decisions and experience acquisition, forming a recursive feedback loop while keeping the VLM models fixed.

To the best of our knowledge, RING-Nav is the first RSI harness designed to enable heterogeneous generalist embodied navigation across diverse tasks and environments without task-specific model training. We evaluate RING-Nav across four complementary settings: language-guided visual navigation in VLN-CE~\citep{krantz2020beyond}, ObjectNav~\citep{batra2020objectnav}, sequential multi-goal navigation in GOAT-Bench~\citep{khanna2024goatbench}, and heterogeneous multi-stage navigation in OmniNavBench~\citep{sun2026beyond}. RING-Nav improves success rate (SR) over EvoNav~\citep{Dai_2026_CVPR} by 19\% on R2R-CE and over ASCENT~\citep{gong2026stairway} by 1.6\%/4\% on HM3D/MP3D ObjectNav. On GOAT-Bench, RING-Nav achieves 75.2\% SR, surpassing SCOPE~\citep{wang2026expand} at 73.7\%. Cross-embodiment evaluations on OmniNavBench further show SR gains of 35\%, 23.75\%, and 5\% over OmniNav~\citep{xue2026omninav} for wheeled, humanoid, and quadruped robots, respectively.
Our main contributions are summarized as follows:
\begin{itemize}
    \item We introduce \textbf{RING-Nav}, an RSI harness for training-free generalist navigation, enabling a unified agent to coordinate heterogeneous navigation objectives without updating model parameters.
    \item We propose spatially grounded tool orchestration (SGTO) that represents task progress, multimodal spatial evidence, episodic memory, and execution feedback in a unified contextualized navigation state (CNS), allowing tool decisions to adapt to evolving task and environmental contexts.
    \item We develop an RSI experience graph (RSI-EG) that converts cross-episode navigation experience into reusable tool-decision knowledge, enabling retrieval-guided adaptation and continuous improvement across tasks and environments without model retraining.
\end{itemize}

\section{Related Works}
\label{related_works}

\textbf{Language-guided Visual Navigation} spans diverse embodied navigation tasks with different goals and interaction requirements. 
Vision-and-Language Navigation in Continuous Environments (VLN-CE) requires agents to follow natural-language instructions without predefined navigation graphs, making continuous-space waypoint selection and path planning essential~\citep{hao2020prevalent,chen2022duet,krantz2020beyond}. 
Training-based methods learn navigation behaviors from trajectory supervision~\citep{zhang2024navid,wei2026streamvln}, whereas zero-shot methods leverage pretrained foundation models without navigation-specific training~\citep{shi2025smartway,qiao2025opennav,Dai_2026_CVPR}. 
Zero-shot Object Goal Navigation (ZS-OGN) emphasizes efficient exploration and semantic reasoning to locate unseen target objects~\citep{majumdar2022zson,yokoyama2024vlfm,yin2024sgnav,zhang2025apexnav,gong2026stairway}. 
Social Navigation (SocialNav) further considers human-populated environments and requires socially compliant motion around people~\citep{song2025vlmsocialnav,munje2025socialnav,chen2026socialnav}. 
Generalist navigation extends these settings toward cross-task navigation with a unified agent~\citep{zhang2024uni,pmlr-v270-long25b,zhang2026embodied,xue2026omninav,gao2026octonav}.

\textbf{Recursive Self-Improvement (RSI)} broadly concerns systems using their own capabilities and feedback to improve themselves, with definitions varying in what is improved and how recursion is realized. Mechanism-level approaches explore self-modifying weights and the optimization of programs or algorithms that drive subsequent improvement~\citep{irie2022selfreferential,zelikman2024stop,ishibashi2025selfdeveloping,zhang2026hyperagents,liu2026evox}. Agent-level approaches enable cumulative improvement through execution-logic modification, successor evaluation, and evolutionary search~\citep{yin2025godel,zhang2026darwin,wang2026huxley}, as well as experience sharing~\citep{weng2026gea} and memory-based adaptation~\citep{ouyang2026reasoningbank}. Self-generated rewards and interaction data also support iterative model improvement~\citep{yuan2024selfrewarding,wu2025metarewarding,zhang2026rsir}. Consistent with our harness-level view of RSI, SpecForge iteratively refines external behavioral specifications using execution feedback while keeping model weights and the search procedure fixed~\citep{cheng2026specforge}. RING-Nav further addresses spatial constraints and context-dependent tool effectiveness in embodied RSI~\citep{liu2026mobiagent} through geometry-aware retrieval and adaptive decision fusion.

\textbf{Physical-World Agents} combine foundation-model reasoning with perception and executable robot skills to interact with real environments. Early approaches employed LLMs to select, refine, and compose robot skills from language instructions, with applications primarily focused on manipulation~\citep{ichter2023saycan,huang2023inner,liang2023code}. Subsequent multimodal agents incorporated VLMs into robotic decision-making, enabling closed-loop task execution through visual feedback~\citep{zhang2025gptarm,zhi2025comerobot}. Agentic navigation has subsequently emerged as an important application, motivated in part by advances in visual grounding and spatial reasoning~\citep{zhou2024navgpt,chen2024spatialvlm}. Recent works have explored both zero-shot and trained agentic navigation: EvoNav~\citep{Dai_2026_CVPR} uses experience-based reasoning for zero-shot VLN-CE, while AgentVLN~\citep{xin2026agentvln} develops a trained agentic VLN framework with a reusable skill library.
Despite these advances, existing agentic navigation methods primarily target individual navigation tasks and do not provide a unified mechanism for coordinating heterogeneous objectives or reusing experience across tasks and environments. RING-Nav addresses this gap by introducing an RSI-based paradigm for training-free heterogeneous generalist navigation.

\section{Method}
\label{method}

\subsection{Framework Overview of Recursive Self-Improving Harness}
\label{Overview}

\begin{figure}[t]
    \centering
    \includegraphics[width=\linewidth]{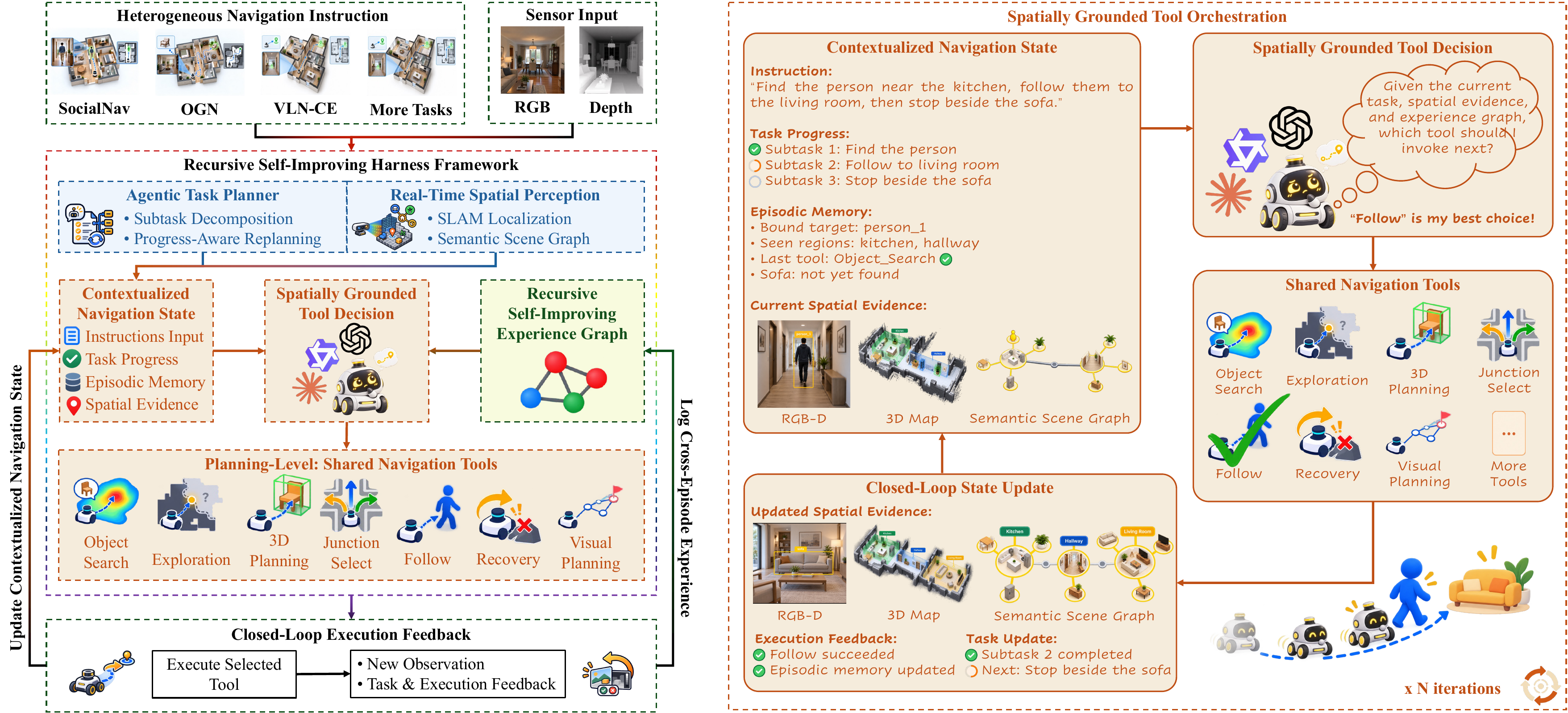}
    \caption{Overview of the RING-Nav framework.
    \textbf{Left:} The hierarchical harness integrates agentic task planning and real-time spatial perception into the CNS to orchestrate shared navigation tools. Execution feedback updates the CNS, while cross-episode experience accumulates in the RSI-EG to guide future tool decisions.
    \textbf{Right:} An example of a single tool-decision iteration. Each episode repeats this closed-loop process until all subtasks are completed.}
    \label{fig:overview_SGTO}
\end{figure}

We formulate generalist navigation as a training-free recursive self-improving (RSI) harness built upon frozen VLM model weights and fixed navigation tools. As illustrated in the left panel of Fig.~\ref{fig:overview_SGTO}, RING-Nav adopts a hierarchical architecture that separates \emph{high-level task planning}, \emph{real-time spatial perception}, and \emph{planning-level tool orchestration}. Given a task specification $g^\tau$, the high-level agentic task planner interprets the instruction and decomposes the overall goal into executable subtasks. In parallel, continuously running perception and localization modules process RGB-D observations to estimate the robot pose~\citep{campos2021orbslam3}, detect objects~\citep{cheng2024yoloworld, mobile_sam}, and maintain geometric and semantic representations of the environment, including a 3D occupancy map~\citep{jiang2026freeocc, zhou2026monocular} and a semantic scene graph~\citep{gu2024conceptgraphs}. The task planner and spatial perception modules jointly provide task progress, episodic memory, and multimodal spatial evidence, which are integrated into a \emph{contextualized navigation state} (CNS) $c_t^\tau$. Conditioned on the CNS, the agent dynamically orchestrates a shared set of planning-level navigation tools $\mathcal{U}$ across heterogeneous tasks. Meanwhile, an RSI experience graph $\mathcal{G}_{\mathrm{exp}}^{(n)}$ accumulates cross-episode experience to guide subsequent tool decisions.

At each decision step, the harness constructs a set of feasible structured actions $\mathcal{A}_t$ from the current CNS $c_t^\tau$. Each structured action $a_t=(u_t,\xi_t)$ specifies a navigation tool $u_t\in\mathcal{U}$ together with its execution parameters $\xi_t$. The frozen VLM evaluates these candidates based on the current task and CNS, while the experience graph independently retrieves historical records from navigation situations similar to the current one. The harness then combines current VLM reasoning with retrieved experience to select the next action:
\begin{equation}
a_t=(u_t,\xi_t)\in\mathcal{A}_t.
\end{equation}
Executing $a_t$ produces a new observation $o_{t+1}$ and execution feedback, which are used to update the CNS from $c_t^\tau$ to $c_{t+1}^\tau$. The agent can therefore revise its tool selection online as new spatial evidence, execution outcomes, and task progress become available.

The same interaction process drives cross-episode self-improvement. For each executed tool transition $u_i\rightarrow u_j$, the harness records the pre-transition navigation context and observed outcome in the corresponding conditional experience set $D_{ij}^{(n)}$. Upon episode completion, task-specific benchmark metrics are mapped to a common historical utility and associated with the executed transitions. These records are then incorporated into the experience graph, updating
$\mathcal{G}_{\mathrm{exp}}^{(n)}$ to
$\mathcal{G}_{\mathrm{exp}}^{(n+1)}$.
Consequently, experience accumulated from previous episodes can be retrieved in subsequent episodes to improve tool orchestration across different tasks and environments.

The following sections describe the online tool-orchestration and cross-episode experience-evolution mechanisms in detail. Complete system architecture and tool implementation details are provided in the appendix~\ref{appendix}.




\subsection{Spatially Grounded Tool Orchestration}
\label{SGTO}

Spatially grounded tool orchestration (SGTO) comprises four components, as illustrated in the right panel of Fig.~\ref{fig:overview_SGTO}:\emph{contextualized navigation state}, which organizes the information required for each decision; \emph{spatially grounded tool decision}, which selects the next tool and its execution arguments; \emph{shared navigation tools}, which provide reusable capabilities across heterogeneous tasks; and \emph{closed-loop state update}, which incorporates execution outcomes into the subsequent decision context.

\textbf{Contextualized navigation state.}
The design of context is central to agentic navigation, as it determines what information is available when selecting the next action. To support heterogeneous tasks and dynamically changing environments, we introduce a navigation-specific \emph{contextualized navigation state} (CNS) that unifies task progress, episodic experience, and multimodal spatial evidence within a shared decision context. This representation allows the agent to coordinate the same set of navigation tools as subtasks evolve and new spatial evidence becomes available.

At decision step $t$, we represent the CNS as $c_t^\tau=(q_t^\tau,\rho_t^\tau,\mathcal{M}_t^{\mathrm{epi}},\mathcal{E}_t^{\mathrm{spa}})$, where $q_t^\tau$ denotes the active subtask, $\rho_t^\tau$ its current progress, $\mathcal{M}_t^{\mathrm{epi}}$ the episodic memory, and $\mathcal{E}_t^{\mathrm{spa}}$ the current spatial evidence.
Specifically, $\mathcal{E}_t^{\mathrm{spa}}=(\mathbf{I}_t,\mathbf{D}_t,\mathbf{T}_t,\mathcal{M}_t^{3D},\mathcal{G}_t^{\mathrm{sem}})$ consists of the current RGB image $\mathbf{I}_t$, depth observation $\mathbf{D}_t$, robot pose $\mathbf{T}_t$, 3D occupancy map $\mathcal{M}_t^{3D}$, and semantic scene graph $\mathcal{G}_t^{\mathrm{sem}}$.
Together, these components provide the information the agent uses for the current tool decision.

\textbf{Spatially grounded tool decision.}
Given $c_t^\tau$, the harness constructs the current feasible action set
$\mathcal{A}_t=\{(u_j,\xi)\mid u_j\in\mathcal{U},\ \xi\in\Xi_j(c_t^\tau)\}$,
where $\Xi_j(c_t^\tau)$ denotes the set of currently feasible arguments for
tool $u_j$ under the CNS $c_t^\tau$.
For example, it may contain currently trackable person identities for
\textit{Follow} or unexplored regions for \textit{Exploration}. For each feasible candidate $(u_j,\xi)\in\mathcal{A}_t$, the frozen VLM agent returns a relative execution likelihood $L_t(j,\xi)\in[0,1]$ conditioned on the current task $g^\tau$, CNS $c_t^\tau$, feasible action set $\mathcal{A}_t$, and retrieved historical experience.
A larger $L_t(j,\xi)$ indicates a stronger current preference for candidate $(u_j,\xi)$. The final tool decision further combines this current reasoning with relevant experience from the RSI-EG, as detailed in Sec.~\ref{RSIEG}.
    
\textbf{Shared navigation tools.}
All tools in $\mathcal{U}$ operate at the planning level and are accessed through a unified interface, allowing the same tool set to be composed across heterogeneous navigation tasks. Our implementation includes \textit{Object Search} for semantic target discovery~\citep{gong2026stairway,li2023blip2}, \textit{Exploration} for frontier-based exploration of unobserved space~\citep{yamauchi1997frontier}, \textit{3D Planning} for geometry-grounded goal reaching through occupancy-map path planning~\citep{hart1968formal,cheng2024yoloworld}, \textit{Junction Select} for selecting among competing spatial branches using navigation experience, \textit{Follow} for dynamic human following~\citep{zhong2024empowering}, \textit{Recovery} for returning to a previously visited safe position after execution failure, and \textit{Visual Planning} for image-conditioned local navigation~\citep{cai2026navdp}.
Each tool receives structured arguments $\xi$ and returns execution status together with updated observations. Implementation details are provided in the supplementary material.

\textbf{Closed-loop state update.}
After executing the selected action $a_t=(u_t,\xi_t)$, the resulting observation $o_{t+1}$ and execution feedback update task progress, episodic memory, and spatial evidence, yielding the next CNS $c_{t+1}^\tau$. The agent then re-evaluates the active subtask and constructs a new feasible action set from the updated state. Thus, tool selection remains closed-loop: successful execution does not necessarily imply subtask completion, while newly acquired spatial evidence may alter the subsequent tool choice.

\subsection{Recursive Self-Improving Experience Graph}
\label{RSIEG}

\begin{figure}[t]
    \centering
    \includegraphics[width=\linewidth]{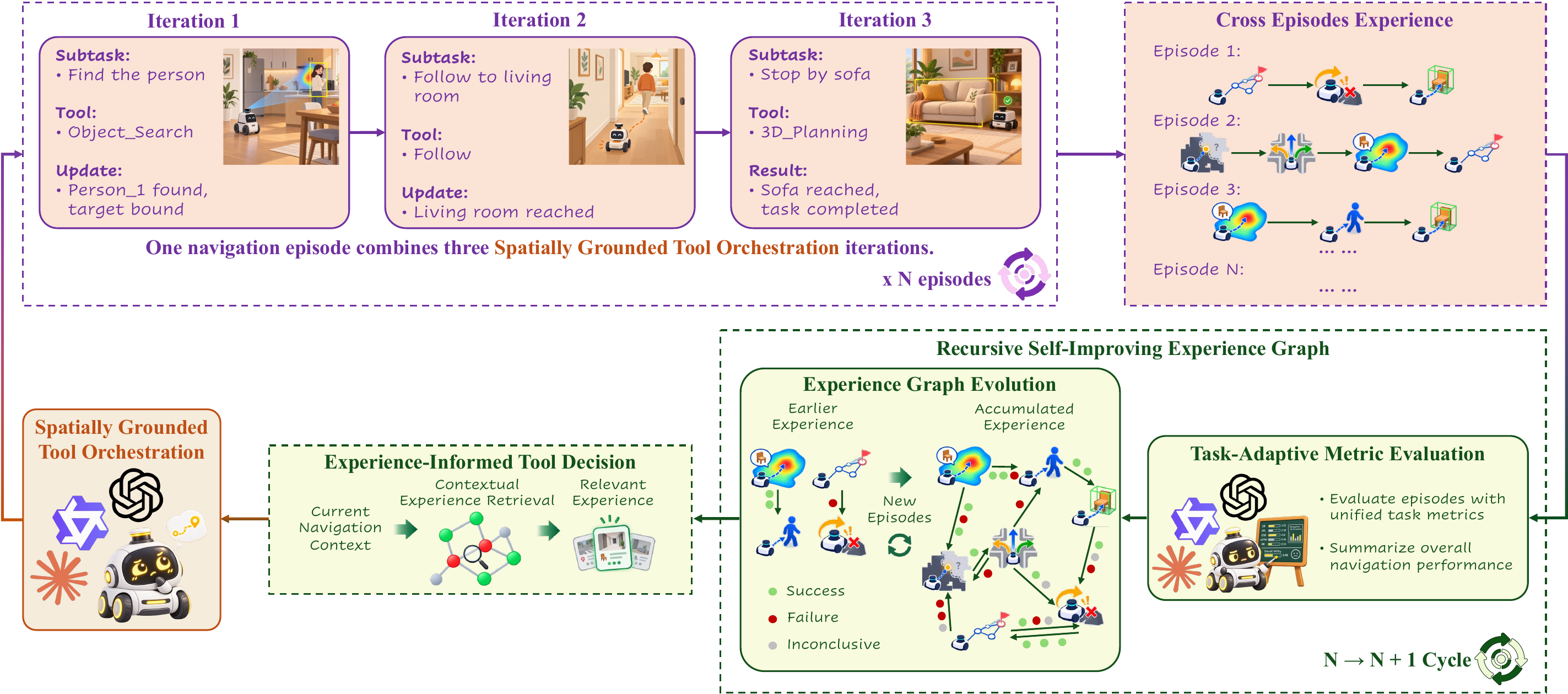}
    \caption{An example of RSI-EG guide tool orchestration. The \textbf{\textcolor{rsipurple}{purple dashed box}} illustrates multiple tool-decision iterations within a single episode, as detailed in Fig.~\ref{fig:overview_SGTO}. As episodes accumulate, the \textbf{\textcolor{rsigreen}{green dashed box}} shows how navigation outcomes are incorporated into the RSI-EG, which retrieves relevant experience to guide subsequent tool decisions.}
    \label{fig:RSIEG}
\end{figure}

While SGTO enables the agent to reason over the current navigation state, it does not by itself accumulate experience across episodes. We therefore introduce a \emph{recursive self-improving experience graph} (RSI-EG), illustrated in Fig.~\ref{fig:RSIEG}, which augments current VLM reasoning with experience accumulated from previous tool transitions. The RSI-EG consists of four operations: \emph{task-adaptive metric evaluation}, which converts heterogeneous episode outcomes into a common utility; \emph{experience graph evolution}, which records tool transitions and their outcomes; \emph{contextual experience retrieval}, which identifies historically similar navigation situations; and \emph{experience-informed tool decision}, which integrates retrieved experience with the VLM's current preference.

\textbf{Task-adaptive metric evaluation.}
Different navigation benchmarks expose different evaluation protocols. ObjectNav, for example, commonly reports success rate (SR) and success-weighted path length (SPL)~\citep{ramakrishnan2021hm3d}, while more comprehensive benchmarks additionally consider metrics such as navigation error (NE), normalized dynamic time warping (nDTW), human-following metrics (HFS/HFR), embodied question-answering accuracy (EQA-ACC), and semantic interaction index (SII)~\citep{krantz2020beyond,sun2026beyond}. To accumulate experience across tasks with heterogeneous evaluation protocols, we map all available episode metrics into a common normalized utility space in which larger values indicate better outcomes.

Let $\mathcal{M}$ denote the global set of supported evaluation metrics. For episode $k$, let $r_{k,q}$ denote its result under metric $q\in\mathcal{M}$, $\delta_{k,q}\in\{0,1\}$ indicate whether $q$ is defined and available for the current task, and $\alpha_q\geq0$ denotes a pre-specified metric weight. We define the task-adaptive historical utility as
\begin{equation}
    G_k =
    \frac{
    \sum_{q\in\mathcal{M}}
    \delta_{k,q}\alpha_q\phi_q(r_{k,q})
    }{
    \sum_{q\in\mathcal{M}}
    \delta_{k,q}\alpha_q
    },
    \label{eq:historical_utility}
\end{equation}
where $\phi_q(\cdot)$ converts heterogeneous metrics to a common $[0,1]$ higher-is-better scale.
For bounded higher-is-better metrics, $\phi_q$ performs linear normalization. For lower-is-better metrics, we reverse their direction after normalization. We use $\phi_{\mathrm{SII}}(r)=1-r/100$ and $\phi_{\mathrm{NE}}(r)=\exp(-r/\sigma_{\mathrm{NE}})$, where $\sigma_{\mathrm{NE}}$ is a fixed navigation-error scale.
Metrics that are not applicable to the current task are excluded by setting $\delta_{k,q}=0$, while reported zero values remain valid observations.

All metric weights and normalization parameters are fixed before held-out evaluation. Importantly, benchmark ground truth is never exposed to the agent or used during online tool selection. The harness receives only the resulting scalar episode-level utility after execution. Consequently, neither the VLM nor the navigation tools are updated using task-specific ground-truth supervision, preserving the training-free nature of the framework. The resulting $G_k$ serves solely as the historical utility associated with the experience generated by episode $k$.

\textbf{Experience graph evolution.}
We represent the experience graph at evolution step $n$ as $\mathcal{G}_{\mathrm{exp}}^{(n)}=(\mathcal{U},\mathcal{E}_{\mathrm{exp}}^{(n)})$, where the nodes are the shared navigation tools in $\mathcal{U}$.
Each directed edge $u_i\rightarrow u_j$ represents a tool transition that has been executed in previous episodes and is associated with a conditional experience set $D_{ij}^{(n)}$.
An unobserved transition therefore has $D_{ij}^{(n)}=\varnothing$ but remains available to the online agent whenever its corresponding structured action belongs to $\mathcal{A}_t$.
Given a candidate $(u_j,\xi)\in\mathcal{A}_t$, we construct a retrieval representation of the current CNS as $x_t^{j,\xi}= [\ell_t^{j,\xi},v_t^{j,\xi},g_t^{j,\xi},h_t]$,
where $\ell_t^{j,\xi}$ captures the current task condition,
$v_t^{j,\xi}$ encodes the visual context,
$g_t^{j,\xi}$ describes the candidate-conditioned local spatial geometry,
and $h_t$ summarizes recent execution behavior.
Whenever the harness executes a transition $u_i\rightarrow u_j$, it records the pre-execution representation $x_t^{j,\xi}$ and the observed execution outcome. After the episode completes and is evaluated, its historical utility $G_k$ is associated with the recorded transitions, which are then appended to the corresponding conditional experience sets $D_{ij}^{(n)}$.
The accumulated records update the graph to $\mathcal{G}_{\mathrm{exp}}^{(n+1)}$.
Both successful and failed executions are retained as historical experience.

\textbf{Contextual experience retrieval.}
For a candidate $(u_j,\xi)\in\mathcal{A}_t$, let $u_i$ denote the most recently executed tool.
We compare the current representation $x_t^{j,\xi}$ with historical records $x_r=[\ell_r,v_r,g_r,h_r]$ in $D_{ij}^{(n)}$ along the four components defined above.
Specifically, we compute $d_T(\ell_t^{j,\xi},\ell_r)$, $d_V(v_t^{j,\xi},v_r)$, $d_G(g_t^{j,\xi},g_r)$, and $d_H(h_t,h_r)$ for task, visual, geometric, and execution-history differences, respectively.
Let $d_f$, $f\in\{T,V,G,H\}$, denote the corresponding component-wise distance.
The overall distance is then
\begin{equation}
    d\left(x_t^{j,\xi},x_r\right)
    =
    \frac{
    \sum_{f\in\{T,V,G,H\}}
    \theta_f
    \eta_{t,r,f}
    d_f
    }{
    \sum_{f\in\{T,V,G,H\}}
    \theta_f
    \eta_{t,r,f}
    },
    \label{eq:experience_distance}
\end{equation}
where $\theta_f$ controls the contribution of each component and $\eta_{t,r,f}\in\{0,1\}$ indicates whether the corresponding comparison is available.
We exclude records without any valid common component from retrieval.
The top-$K$ most relevant historical records are retrieved according to the distance $d(x_t^{j,\xi},x_r)$ from the current navigation situation:
\begin{equation}
    \mathcal{N}_{ij}^{(n)}(x_t^{j,\xi})
    =
    \operatorname{TopK}_{r\in D_{ij}^{(n)}}
    \exp\left(
    -\frac{
    d(x_t^{j,\xi},x_r)
    }{\tau}
    \right),
    \label{eq:experience_retrieval}
\end{equation}
where $\tau$ controls the similarity decay.

\textbf{Experience-informed tool decision.}
The retrieved records are aggregated into a context-conditioned historical value
\begin{equation}
    Q_{ij}^{(n)}(x_t^{j,\xi})
    =
    \frac{
    \kappa\mu_0+
    \sum\limits_{r\in
    \mathcal{N}_{ij}^{(n)}(x_t^{j,\xi})}
    \exp\left(
    -\frac{d(x_t^{j,\xi},x_r)}{\tau}
    \right)
    G_{e(r)}
    }{
    \kappa+
    \sum\limits_{r\in
    \mathcal{N}_{ij}^{(n)}(x_t^{j,\xi})}
    \exp\left(
    -\frac{d(x_t^{j,\xi},x_r)}{\tau}
    \right)
    },
    \label{eq:experience_value}
\end{equation}
where $e(r)$ denotes the episode containing record $r$, and $G_{e(r)}$ is its
historical utility computed by Eq.~\ref{eq:historical_utility}.
$\mu_0$ is a neutral prior and $\kappa$ controls its strength.
We then estimate the effective historical support and its influence on the
current decision:
\begin{equation}
    \lambda_{ij}^{(n)}(x_t^{j,\xi})
    =
    \lambda_{\max}
    \frac{
    \sum\limits_{r\in\mathcal{N}_{ij}^{(n)}(x_t^{j,\xi})}
    \exp\left(
    -\frac{d(x_t^{j,\xi},x_r)}{\tau}
    \right)
    }{
    \sum\limits_{r\in\mathcal{N}_{ij}^{(n)}(x_t^{j,\xi})}
    \exp\left(
    -\frac{d(x_t^{j,\xi},x_r)}{\tau}
    \right)
    + n_0
    },
    \label{eq:experience_influence}
\end{equation}
Here, $\lambda_{\max}\leq1$ bounds the influence of historical experience and
$n_0$ controls how quickly it increases with historical support.
The current-task score $L_t(j,\xi)$ defined in Sec.~\ref{SGTO} is updated after the VLM incorporates the retrieved experience.
We further combine the updated VLM reasoning $L_t(j,\xi)$ with context-conditioned historical value $Q_{ij}^{(n)}(x_t^{j,\xi})$ to select the next structured action:
\begin{equation}
    a_t=(u_t,\xi_t)
    =
    \arg\max_{(u_j,\xi)\in\mathcal{A}_t}
    \left\{
    \left[
    1-\lambda_{ij}^{(n)}(x_t^{j,\xi})
    \right]L_t(j,\xi)
    +
    \lambda_{ij}^{(n)}(x_t^{j,\xi})
    Q_{ij}^{(n)}(x_t^{j,\xi})
    \right\}.
    \label{eq:experience_guided_decision}
\end{equation}
If no relevant historical record is available, $\lambda_{ij}^{(n)}(x_t^{j,\xi})=0$, so the decision relies on $L_t(j,\xi)$ based on VLM reasoning without retrieved experience.
As new transition outcomes accumulate, the RSI-EG updates the historical guidance for future tool decisions while keeping the VLM model weights and navigation tools fixed.

\par

\section{Experiments}
\label{experiments}

We evaluate RING-Nav across diverse navigation settings to assess its generality and self-improvement capability. Sec.~\ref{cross} evaluates performance on individual navigation tasks, including instruction following and object navigation. Sec.~\ref{heterogeneous} evaluates heterogeneous multi-stage navigation. Sec.~\ref{ablation} studies the effects of VLM backbones and key framework components. RSI-EG is populated using experience collected from development episodes and frozen before testing; no test-set interaction, benchmark metric, or evaluation-derived utility is written back into the graph. All VLM and navigation-module parameters remain frozen.

\begin{table*}[t]
\caption{Performance comparison of the instruction-following navigation task on the R2R-CE benchmark. The best result in each metric is shown in \textbf{bold}.}
\label{tab:vln_ce}
\begin{center}
\begin{tabular}{lccccc}
\toprule
\textbf{Method}
& \textbf{SR}$\uparrow$
& \textbf{SPL}$\uparrow$
& \textbf{OSR}$\uparrow$
& \textbf{nDTW}$\uparrow$
& \textbf{NE}$\downarrow$ \\
\midrule

\rowcolor{supervisedbg}
\multicolumn{6}{l}{\textbf{Supervised Learning Methods}} \\
\midrule
CMA~\citep{hong2022bridging}
& 37 & 32.17 & 45 & 50.77 & 6.92 \\
RecBERT~\citep{hong2022bridging}
& 48 & 43.22 & 57 & 54.81 & 5.80 \\
BEVBert~\citep{an2023bevbert}
& 60 & \textbf{53.41} & 64 & 61.40 & 5.13 \\
ETPNav~\citep{an2024etpnav}
& 58 & 52.19 & 63 & 61.16 & 5.16 \\
\midrule

\rowcolor{trainingfreebg}
\multicolumn{6}{l}{\textbf{Training-Free Methods}} \\
\midrule
LXMERT~\citep{hong2022bridging}
& 2 & 1.87 & 22 & 18.73 & 10.84 \\
MapGPT-CE-GPT4o~\citep{chen2024mapgpt}
& 7 & 5.04 & 21 & -- & 8.16 \\
DiscussNav-GPT4~\citep{long2024discuss}
& 11 & 10.51 & 15 & 42.87 & 7.77 \\
NavGPT-CE-GPT4~\citep{zhou2024navgpt}
& 16.3 & 10.20 & 26.9 & -- & 8.37 \\
Open-Nav-GPT4o~\citep{qiao2025opennav}
& 19 & 16.10 & 23 & 45.79 & 6.70 \\
Open-Nav-Gemini-2.5-pro~\citep{qiao2025opennav}
& 23 & 19.90 & 30 & 49.51 & 7.28 \\
EvoNav-GPT4o~\citep{Dai_2026_CVPR}
& 30 & 24.91 & 35 & 56.32 & 5.97 \\
EvoNav-Gemini-2.5-pro~\citep{Dai_2026_CVPR}
& 43 & 37.77 & 51 & 62.38 & \textbf{5.04} \\
\midrule

\rowcolor{oursbg}
\textbf{RING-Nav-GPT4o}
& 60 & 52.20 & 63 & 61.55 & 5.19 \\
\rowcolor{oursbg}
\textbf{RING-Nav-GPT5.5}
& \textbf{62} & 52.47 & \textbf{66} & \textbf{64.84} & 5.07 \\
\bottomrule
\end{tabular}
\end{center}
\end{table*}

\subsection{Evaluation on Individual Navigation Tasks}
\label{cross}

\textbf{Performance on VLN-CE~\citep{krantz2020beyond}.}
We evaluate instruction-following navigation on R2R-CE~\citep{anderson2018vision} under the standard VLN-CE protocol used by recent zero-shot methods~\citep{qiao2025opennav}. Table~\ref{tab:vln_ce} compares RING-Nav with representative supervised and training-free approaches using success rate (SR), success weighted by path length (SPL), oracle success rate (OSR), normalized Dynamic Time Warping (nDTW), and navigation error (NE).
RING-Nav-GPT5.5 achieves 62\% SR and 52.47\% SPL, improving over EvoNav~\citep{Dai_2026_CVPR} by 19.0 and 14.70 percentage points, respectively, while achieving the best SR, SPL, OSR, and nDTW among training-free methods. With the same GPT-4o backbone, RING-Nav improves SR from 30\% to 60\% and SPL from 24.91\% to 52.20\%, while reducing NE from 5.97 to 5.19. The consistent gains across VLM backbones highlight the contribution of the proposed navigation harness beyond the underlying VLM.

\textbf{Performance on OGN~\citep{batra2020objectnav}.}
We further evaluate zero-shot object-goal navigation on HM3D~\citep{yadav2023hm3dsem,ramakrishnan2021hm3d} and MP3D~\citep{chang2017matterport3d} under the standard Habitat ObjectNav protocol. As shown in Table~\ref{tab:objectnav}, RING-Nav achieves 67.0\% SR and 33.8\% SPL on HM3D, improving over ASCENT~\citep{gong2026stairway} by 1.6 and 0.3 percentage points. On MP3D, it achieves 48.5\% SR and 17.5\% SPL, exceeding ASCENT by 4.0 and 2.0 percentage points. Compared with ApexNav~\citep{zhang2025apexnav}, which obtains higher SPL on MP3D, RING-Nav improves SR by 9.3 percentage points while maintaining comparable path efficiency.

\begin{table}[t]
\caption{Performance comparison on HM3D and MP3D ObjectNav. The best result in each metric is shown in \textbf{bold}.}
\label{tab:objectnav}
\begin{center}
\begin{tabular}{lcccc}
\toprule
& \multicolumn{2}{c}{\textbf{HM3D}}
& \multicolumn{2}{c}{\textbf{MP3D}} \\
\cmidrule(lr){2-3}\cmidrule(lr){4-5}
\textbf{Method}
& \textbf{SR}$\uparrow$ & \textbf{SPL}$\uparrow$
& \textbf{SR}$\uparrow$ & \textbf{SPL}$\uparrow$ \\
\midrule
ZSON~\citep{majumdar2022zson}
& 25.5 & 12.6 & 15.3 & 4.8 \\
L3MVN~\citep{yu2023l3mvn}
& 50.4 & 23.1 & 34.9 & 14.5 \\
PixNav~\citep{cai2024pixnav}
& 37.9 & 20.5 & -- & -- \\
VLFM~\citep{yokoyama2024vlfm}
& 50.9 & 23.6 & 32.5 & 15.9 \\
SG-Nav~\citep{yin2024sgnav}
& 54.0 & 24.9 & 40.2 & 16.0 \\
ActPept~\citep{guo2024object}
& -- & -- & 39.8 & 17.4 \\
InstructNav~\citep{pmlr-v270-long25b}
& 58.0 & 20.9 & -- & -- \\
ApexNav~\citep{zhang2025apexnav}
& 59.6 & 33.0 & 39.2 & \textbf{17.8} \\
MFNP~\citep{zhang2025mfnp}
& 58.3 & 26.7 & 41.1 & 15.4 \\
ASCENT~\citep{gong2026stairway}
& 65.4 & 33.5 & 44.5 & 15.5 \\
\midrule
\rowcolor{oursbg}
\textbf{RING-Nav}
& \textbf{67.0} & \textbf{33.8} & \textbf{48.5} & 17.5 \\
\bottomrule
\end{tabular}
\end{center}
\end{table}

\begin{table}[t]
\caption{Performance comparison of sequential multi-goal navigation on GOAT-Bench. The best GPT-4o result in each metric is shown in \textbf{bold}.}
\label{tab:goatbench}
\begin{center}
\begin{tabular}{lrr}
\toprule
\textbf{Method} & \textbf{SR}$\uparrow$ & \textbf{SPL}$\uparrow$ \\
\midrule
\multicolumn{3}{l}{\textit{GPT-4o}} \\
Explore-EQA~\citep{ren2024explore} & 55.0 & 37.9 \\
ReEXplore~\citep{zhang2025reexplore} & 59.8 & 42.5 \\
ConceptGraph~\citep{gu2024conceptgraphs} & 67.8 & 48.1 \\
3D-Mem~\citep{yang2025mem} & 68.9 & 48.9 \\
HGR~\citep{chen2026hgr} & 72.4 & \textbf{56.2} \\
HIMM~\citep{li2026himm} & 72.8 & 56.1 \\
SCOPE~\citep{wang2026expand} & 73.7 & 53.5 \\
\midrule
\rowcolor{oursbg}
\textbf{RING-Nav} & \textbf{75.2} & 54.2 \\
\midrule
\multicolumn{3}{l}{\textit{GPT-5.5}} \\
\rowcolor{oursbg}
\textbf{RING-Nav} & 76.6 & 56.7 \\
\bottomrule
\end{tabular}
\end{center}
\end{table}

ObjectNav is particularly challenging for agentic navigation because success depends heavily on spatial perception and exploration, while the sparse goal specification provides limited scope for language-based reasoning. RING-Nav addresses this through tool-level spatial decision-making: \textit{ObjectSearch} combines semantic and geometric cues for frontier exploration, while \textit{JunctionSelect} leverages context-matched experience to avoid ineffective branches and redundant exploration. Despite being designed for generalist navigation, RING-Nav therefore transfers effectively to task-specific object navigation.

\begin{table}[t]
\caption{Performance comparison across three robot types in OmniNavBench. Higher is better for all metrics except SII. Bold indicates the best result for each robot type.}
\label{tab:omninavbench}
\begin{center}
\begin{tabular}{*{10}{l}}
\toprule
\textbf{Method} & \textbf{Robot} & \textbf{SR}$\uparrow$ & \textbf{SPL}$\uparrow$ & \textbf{OSR}$\uparrow$ & \textbf{CSR}$\uparrow$ & \textbf{SGC}$\uparrow$ & \textbf{HFS}$\uparrow$ & \textbf{HFR}$\uparrow$ & \textbf{SII}$\downarrow$ \\
\midrule
\multirow{3}{0.17\linewidth}{\raggedright MTU3D\\\citep{zhu2025move}}
& Wheeled   & 0.00 & 0.00 & 2.50  & 0.00 & 25.43 & 2.33 & 25.97 & \textbf{1.66} \\
& Humanoid  & 0.00 & 0.00 & 7.50  & 0.00 & 25.37 & 0.00 & 21.41 & 8.13 \\
& Quadruped & 0.00 & 0.00 & 10.00 & 2.50 & 28.17 & 0.00 & 14.19 & 8.52 \\
\midrule
\multirow{3}{0.17\linewidth}{\raggedright PoliFormer\\\citep{zeng2024poliformer}}
& Wheeled   & 0.00 & 0.00 & 1.25  & 0.00 & 23.43 & 2.33  & 25.15 & 2.17 \\
& Humanoid  & 0.00 & 0.00 & 5.00  & 0.00 & 23.05 & 0.00  & 20.99 & 7.44 \\
& Quadruped & 0.00 & 0.00 & 17.50 & 2.50 & 24.27 & 13.95 & 9.80  & \textbf{4.11} \\
\midrule
\multirow{3}{0.17\linewidth}{\raggedright Uni-NaVid\\\citep{zhang2024uni}}
& Wheeled   & 2.50 & 1.20 & 3.75  & 0.00 & 35.32 & 39.53 & 55.87 & 8.77 \\
& Humanoid  & 0.00 & 0.00 & 8.75  & 1.25 & 33.22 & 13.95 & 39.97 & 14.43 \\
& Quadruped & 3.75 & 1.85 & 10.00 & 0.00 & 29.45 & 4.65  & 22.66 & 13.70 \\
\midrule
\multirow{3}{0.17\linewidth}{\raggedright OmniNav\\\citep{xue2026omninav}}
& Wheeled   & 1.25  & 1.16  & 5.00  & 3.75  & 34.12 & 39.53 & 61.81 & 13.65 \\
& Humanoid  & 2.50  & 1.50  & 3.75  & 2.50  & 26.81 & 18.60 & 34.88 & 20.69 \\
& Quadruped & 23.75 & 20.41 & 28.75 & 10.00 & 43.91 & 16.28 & 28.77 & 19.08 \\
\midrule
\rowcolor{oursbg}
& Wheeled   & \textbf{36.25} & \textbf{24.39} & \textbf{41.25} & \textbf{16.25} & \textbf{66.74} & \textbf{56.15} & \textbf{72.01} & 8.68 \\
\rowcolor{oursbg}
& Humanoid  & \textbf{26.25} & \textbf{22.55} & \textbf{32.50} & \textbf{10.00} & \textbf{43.21} & \textbf{53.80} & \textbf{69.41} & \textbf{7.42} \\
\rowcolor{oursbg}
\multirow{-3}{*}{\textbf{RING-Nav}}
& Quadruped & \textbf{28.75} & \textbf{21.24} & \textbf{33.75} & \textbf{13.75} & \textbf{57.33} & \textbf{53.48} & \textbf{69.66} & 9.83 \\
\bottomrule
\end{tabular}
\end{center}
\end{table}

\subsection{Evaluation on Multi-Stage Navigation Tasks}
\label{heterogeneous}


\textbf{Performance on GOAT-Bench~\citep{khanna2024goatbench}.} We evaluate sequential multi-goal navigation using the 278-subtask protocol folowing previous works experiment setting~\citep{li2026himm}, which permits scene-memory reuse across subtasks within an episode. As shown in Table~\ref{tab:goatbench}, RING-Nav with GPT-4o achieves 75.2\% SR and 54.2\% SPL, outperforming SCOPE~\citep{wang2026expand} at 73.7\% SR and 53.5\% SPL. With GPT-5.5, performance further improves to 76.6\% SR and 56.7\% SPL. The results demonstrate effectiveness under a lifelong navigation protocol across successive goals specified through categories, language descriptions, and images.

\textbf{Performance on OmniNavBench~\citep{sun2026beyond}.} We evaluate heterogeneous generalist navigation across wheeled, humanoid, and quadruped robots. Unlike individual navigation tasks, each instruction combines language-guided navigation, object search, relative-distance movement, human following, and person avoidance. As shown in Table~\ref{tab:omninavbench}, RING-Nav improves SR/SPL over OmniNav~\citep{xue2026omninav} from 1.25\%/1.16\% to 36.25\%/24.39\% for wheeled robots, from 2.50\%/1.50\% to 26.25\%/22.55\% for humanoids, and from 23.75\%/20.41\% to 28.75\%/21.24\% for quadrupeds. RING-Nav also achieves the highest SGC, HFS, and HFR across all three robot types. These results support the applicability of our framework across robot embodiments and its ability to coordinate heterogeneous tools over multi-stage tasks.

\begin{table}[t]
\caption{VLM backbone and component ablations across four navigation benchmarks. Best results are shown in \textbf{bold}.}
\label{tab:ablation}
\begin{center}
\begin{tabular}{lcccccccc}
\toprule
\multirow{2}{*}{\textbf{Method}}
& \multicolumn{2}{c}{\textbf{R2R-CE}}
& \multicolumn{2}{c}{\textbf{OGN-HM3D}}
& \multicolumn{2}{c}{\textbf{OGN-MP3D}}
& \multicolumn{2}{c}{\textbf{OmniNavBench}} \\
\cmidrule(lr){2-3}\cmidrule(lr){4-5}\cmidrule(lr){6-7}\cmidrule(lr){8-9}
& SR$\uparrow$ & SPL$\uparrow$ & SR$\uparrow$ & SPL$\uparrow$ & SR$\uparrow$ & SPL$\uparrow$ & SR$\uparrow$ & SPL$\uparrow$ \\
\midrule
\rowcolor{oursbg}
\textbf{RING-Nav-GPT5.5}
& \textbf{62.0} & \textbf{52.47} & \textbf{67.0} & \textbf{33.8} & \textbf{48.5} & \textbf{17.5} & \textbf{28.75} & \textbf{21.24} \\
\midrule
\rowcolor{supervisedbg}
\multicolumn{9}{l}{\textit{VLM Backbone Ablation}} \\
RING-Nav-GPT4o
& 60.0 & 52.20 & 66.7 & 32.2 & 47.9 & 17.1 & \textbf{28.75} & 19.26 \\
RING-Nav-Qwen2.5-VL-7B
& 57.0 & 47.98 & 66.5 & 32.4 & 48.1 & 16.8 & 27.50 & 17.04 \\
\midrule
\rowcolor{trainingfreebg}
\multicolumn{9}{l}{\textit{Component Ablation}} \\
RING-Nav (w/o CNS, RSI-EG)
& 24.0 & 12.70 & 49.2 & 19.9 & 33.5 & 10.2 & -- & -- \\
RING-Nav (w/o RSI-EG)
& 37.0 & 32.60 & 53.3 & 26.0 & 34.9 & 13.3 & 12.50 & 8.41 \\
\bottomrule
\end{tabular}
\end{center}
\end{table}

\begin{figure}[t]
\centering
\begin{minipage}[t]{0.49\textwidth}
    \centering
    \includegraphics[width=\linewidth]{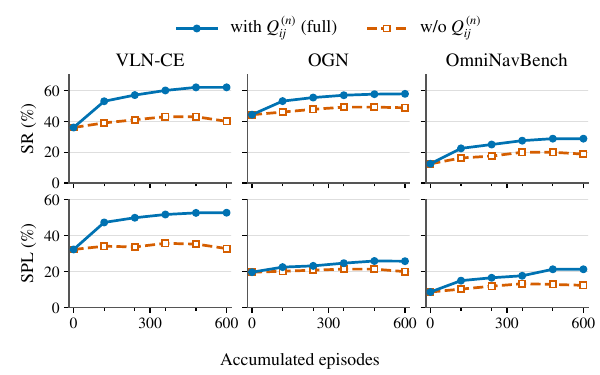}
    \caption{Ablation studies on RSI-EG evolution.
    Navigation performance across successive episodes in three tasks; we report SR/SPL with and without context-conditioned historical value.}
    \label{fig:rsi_progression}
\end{minipage}\hfill%
\begin{minipage}[t]{0.49\textwidth}
    \centering
    \includegraphics[width=\linewidth]{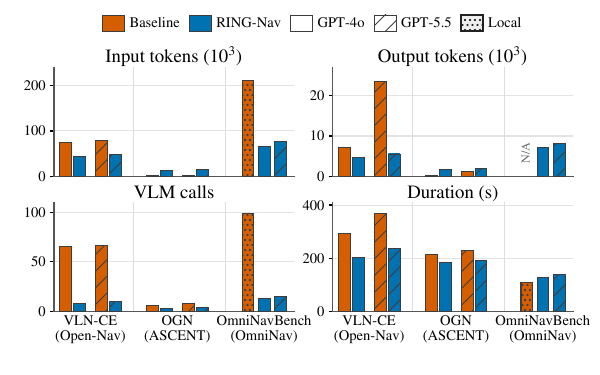}
    \caption{Performance comparison of inference cost and efficiency.
    Baselines and RING-Nav costs across tasks and model backbones. Lower value is better. N/A denotes unavailable data.}
    \label{fig:inference_efficiency}
\end{minipage}
\end{figure}

\subsection{Ablation Study}
\label{ablation}

\textbf{VLM Backbone Ablation.}
Table~\ref{tab:ablation} shows that RING-Nav remains effective across VLM backbones. Replacing GPT-5.5 with Qwen2.5-VL-7B reduces SR by only 5.0 percentage points on R2R-CE and less than 1 percentage point on both HM3D and MP3D ObjectNav. On OmniNavBench, GPT-4o and Qwen2.5-VL-7B achieve 28.75\% and 27.50\% SR, respectively. These results indicate that RING-Nav is not tightly coupled to a particular VLM backbone.

\textbf{Component Ablation.}
Removing CNS and RSI-EG substantially degrades performance, while adding each component yields consistent gains. Introducing CNS increases SR from 24.0\% to 37.0\% on VLN-CE and from 49.2\%/33.5\% to 53.3\%/34.9\% on OGN. Adding RSI-EG further increases SR to 62.0\%, 67.0\%, and 48.5\% on R2R-CE, HM3D, and MP3D, respectively. On OmniNavBench, RSI-EG more than doubles SR from 12.50\% to 28.75\% and increases SPL from 8.41\% to 21.24\%. The larger relative gain on OmniNavBench reflects its greater demand for heterogeneous tool coordination, whereas OGN relies heavily on underlying perception and exploration. These results demonstrate the complementary roles of spatially grounded context and cross-episode experience in effective tool orchestration.

\textbf{RSI-EG Evolution.}
To assess cumulative improvement and the contribution of utility guidance, we evaluate RING-Nav with and without $Q_{ij}^{(n)}$ over 0--600 accumulated episodes on VLN-CE, OGN, and OmniNavBench. As shown in Fig.~\ref{fig:rsi_progression}, the full method achieves average SR/SPL gains of 18.6\%/13.0\% and outperforms w/o $Q_{ij}^{(n)}$ by 13.7\%/11.5\% at 600 episodes. These results support cumulative navigation improvement through RSI-EG updates and the role of $Q_{ij}^{(n)}$ in sustaining these gains. Detailed results and more analysis are provided in the appendix.

\subsection{Inference Cost and Efficiency.}
We compare token usage, VLM calls, and wall-clock duration across the three tasks in Fig.~\ref{fig:inference_efficiency}. We select Open-Nav, ASCENT, and OmniNav as baselines in each task. With the same GPT backbone, RING-Nav reduces VLM calls by 84.8--87.0\% on VLN-CE and 51.0--52.7\% on OGN, while shortening execution time by 30.7--35.6\% and 14.2--16.3\% respectively. We reduce both input and output tokens on VLN-CE and input tokens on OmniNavBench, and our performance remains comparable to ASCENT on tasks such as OGN, which rely less on VLM reasoning. Our runtime is fairly balanced across tasks and remains comparable to these representative methods. These results show that our hierarchical architecture reduces model calls while maintaining competitive token and runtime costs. More detailed results are provided in the appendix.

\section{Discussion and Conclusion}
\label{conclusion}

We presented {RING-Nav}, a recursive self-improving (RSI) harness for training-free heterogeneous generalist navigation. By integrating task planning and real-time spatial perception into a {contextualized navigation state} (CNS), RING-Nav enables a unified agent to coordinate shared navigation tools across diverse objectives and environments. Combined with the RSI experience graph (RSI-EG), spatially grounded tool orchestration (SGTO) allows the agent to reuse cross-episode experience and adapt its decisions without updating model parameters. Experiments on VLN-CE, ObjectNav, and OmniNavBench demonstrate strong performance across both individual and heterogeneous multi-stage navigation tasks.
Future work will investigate more adaptive experience-graph management, including experience selection, retention, and pruning, together with more efficient retrieval mechanisms for scalable long-term self-improvement.

\bibliography{main}
\bibliographystyle{tmlr}

\clearpage
\appendix
\section{Appendix}
\label{appendix}

\subsection{More Experiments and Analyses}

\textbf{RSI-EG Evolution and Utility-Guidance Ablation.} We evaluate cumulative navigation improvement at 0, 120, 240, 360, 480, and 600 accumulated development episodes on VLN-CE, OGN, and OmniNavBench. Each updated RSI-EG guides experience collection in the following round, while the corresponding graph version is frozen during held-out evaluation. Test interactions and evaluation-derived utilities are not written back into the graph. OGN results are averaged over HM3D and MP3D.
To assess the contribution of explicit historical-utility guidance, we compare the full method (\textbf{with $Q_{ij}^{(n)}$}) against a \textbf{w/o $Q_{ij}^{(n)}$} variant that retains experience-informed VLM reasoning but removes the explicit historical-utility contribution to tool selection. Multiple navigation tools can successfully complete the same subgoal, so tool selection does not generally admit a unique ground-truth label. We therefore assess the resulting navigation policy using SR and SPL.

\begin{table}[h]
\caption{Navigation performance across successive experience-collection rounds. The full method uses explicit historical-utility guidance $Q_{ij}^{(n)}$, while w/o $Q_{ij}^{(n)}$ retains experience-informed VLM reasoning without this guidance. Columns indicate accumulated development episodes; SR and SPL are percentages.}
\label{tab:rsi_progression}
\begin{center}
\begin{tabular}{*{9}{l}}
\toprule
\textbf{Mode} & \textbf{Task} & \textbf{Metric} & \textbf{0} & \textbf{120} & \textbf{240} & \textbf{360} & \textbf{480} & \textbf{600} \\
\midrule
\multirow{6}{*}{with $Q_{ij}^{(n)}$}
& \multirow{2}{*}{VLN-CE}
& SR  & 36.0 & 53.0 & 57.0 & 60.0 & \textbf{62.0} & \textbf{62.0} \\
&
& SPL & 32.2 & 47.2 & 49.8 & 51.6 & 52.5 & \textbf{52.6} \\
\cmidrule(lr){2-9}
& \multirow{2}{*}{OGN}
& SR  & 44.3 & 53.1 & 55.4 & 56.9 & 57.6 & \textbf{57.8} \\
&
& SPL & 19.6 & 22.4 & 23.1 & 24.6 & \textbf{25.8} & 25.7 \\
\cmidrule(lr){2-9}
& \multirow{2}{*}{OmniNavBench}
& SR  & 12.5 & 22.5 & 25.0 & 27.5 & \textbf{28.8} & \textbf{28.8} \\
&
& SPL & 8.6 & 14.9 & 16.5 & 17.6 & \textbf{21.2} & \textbf{21.2} \\
\midrule
\multirow{6}{*}{w/o $Q_{ij}^{(n)}$}
& \multirow{2}{*}{VLN-CE}
& SR  & 36.0 & 39.0 & 41.0 & \textbf{43.0} & \textbf{43.0} & 40.0 \\
&
& SPL & 32.2 & 34.0 & 33.6 & \textbf{35.6} & 35.2 & 32.7 \\
\cmidrule(lr){2-9}
& \multirow{2}{*}{OGN}
& SR  & 44.3 & 46.0 & 47.8 & \textbf{49.2} & \textbf{49.2} & 48.8 \\
&
& SPL & 19.6 & 20.1 & 20.7 & \textbf{21.3} & \textbf{21.3} & 19.9 \\
\cmidrule(lr){2-9}
& \multirow{2}{*}{OmniNavBench}
& SR  & 12.5 & 16.3 & 17.5 & \textbf{20.0} & \textbf{20.0} & 18.8 \\
&
& SPL & 8.6 & 10.2 & 11.8 & \textbf{13.2} & 12.8 & 12.3 \\
\bottomrule
\end{tabular}
\end{center}
\end{table}

Table~\ref{tab:rsi_progression} provides the detailed results underlying Fig.~\ref{fig:rsi_progression}. Averaged across the three benchmarks, the full method's SR/SPL increase from 30.9\%/20.1\% initially to 49.5\%/33.2\% at the final checkpoint, compared with 35.9\%/21.6\% for w/o $Q_{ij}^{(n)}$. The full method generally improves before approaching saturation, whereas w/o $Q_{ij}^{(n)}$ loses part of its gains in later rounds. These results support both cumulative navigation improvement through successive RSI-EG updates and the contribution of explicit historical-utility guidance beyond presenting retrieved experience to the VLM alone.

\textbf{Sensitivity to Experience-Collection Order.} To assess whether experience-collection order affects navigation performance, we repeat experience collection using three random permutations of the same 120 development episodes on VLN-CE, OGN, and OmniNavBench. Each order produces a separate RSI-EG configuration, which is frozen during held-out evaluation. The model parameters, navigation tools, and retrieval and fusion settings remain fixed. We average OGN results over HM3D and MP3D. We report SR and SPL for each order, together with the initial performance before experience accumulation.

\begin{table}[t]
\caption{Sensitivity to experience-collection order. Orders 1--3 are three random permutations of the same 120 development episodes. SR and SPL are percentages. Range denotes the maximum minus the minimum across the three orders.}
\label{tab:episode_order}
\begin{center}
\begin{tabular}{*{7}{l}}
\toprule
\textbf{Task} & \textbf{Metric} & \textbf{0 episodes} & \textbf{Order 1} & \textbf{Order 2} & \textbf{Order 3} & \textbf{Range} \\
\midrule
\multirow{2}{*}{VLN-CE}
& SR  & 36.0 & 53.0 & 54.0 & 53.0 & 1.0 \\
& SPL & 32.2 & 47.2 & 46.4 & 48.1 & 1.7 \\
\midrule
\multirow{2}{*}{OGN}
& SR  & 44.3 & 53.1 & 52.2 & 52.7 & 0.9 \\
& SPL & 19.6 & 22.4 & 22.7 & 22.5 & 0.3 \\
\midrule
\multirow{2}{*}{OmniNavBench}
& SR  & 12.5 & 22.5 & 22.5 & 23.8 & 1.3 \\
& SPL & 8.6 & 14.9 & 14.6 & 15.2 & 0.6 \\
\bottomrule
\end{tabular}
\end{center}
\end{table}

As shown in Table~\ref{tab:episode_order}, SR remains within 53.0\%--54.0\%, 52.2\%--53.1\%, and 22.5\%--23.8\% on VLN-CE, OGN, and OmniNavBench, respectively, with similarly small variation in SPL. All three orders improve over the initial configuration, suggesting that experience-collection order has limited impact on navigation performance under the tested protocol.

\textbf{Inference Cost and Efficiency.} We measure average input and output tokens, VLM calls, and wall-clock duration per episode on VLN-CE, OGN, and OmniNavBench. We run experiments on a workstation equipped with an Intel Core i9-14900KF CPU and one NVIDIA GeForce RTX 5090 GPU with 32 GB of VRAM. We compare against Open-Nav~\citep{qiao2025opennav} on VLN-CE and ASCENT~\citep{gong2026stairway} on OGN, using GPT-4o and GPT-5.5 for backbone-specific comparisons. On OmniNavBench, OmniNav~\citep{xue2026omninav} uses its original local model.

Wall-clock duration measures the complete episode. For RING-Nav, this includes remote API communication and service waiting, whereas OmniNav performs inference locally. OmniNav directly predicts continuous waypoints and associated arrival/orientation outputs. Its output-token count is therefore not defined under this interface and is reported as "--".

\begin{table}[t]
\caption{Mean inference cost and efficiency per episode. Duration is measured in seconds. OmniNav uses its original local model; -- denotes an output-token count that is not applicable to its prediction interface.}
\label{tab:inference_efficiency}
\begin{center}
\begin{tabular}{lllrrrr}
\toprule
\textbf{Task} & \textbf{Method} & \textbf{Model}
& \textbf{\shortstack{Input\\tokens}} & \textbf{\shortstack{Output\\tokens}}
& \textbf{\shortstack{VLM\\calls}} & \textbf{\shortstack{Duration\\(s)}} \\
\midrule
\multirow{4}{*}{VLN-CE}
& \multirow{2}{*}{Open-Nav} & GPT-4o
& 74,620 & 7,153.03 & 65.60 & 294.97 \\
& & GPT-5.5
& 78,771 & 23,579.00 & 66.93 & 369.45 \\
\cmidrule(lr){2-7}
& \multirow{2}{*}{RING-Nav} & GPT-4o
& 43,637 & 4,680.00 & 8.52 & 204.27 \\
& & GPT-5.5
& 47,863 & 5,583.00 & 10.15 & 237.85 \\
\midrule
\multirow{4}{*}{OGN}
& \multirow{2}{*}{ASCENT} & GPT-4o
& 2,441 & 315.10 & 6.37 & 215.14 \\
& & GPT-5.5
& 2,512 & 1,219.27 & 7.70 & 230.60 \\
\cmidrule(lr){2-7}
& \multirow{2}{*}{RING-Nav} & GPT-4o
& 13,034 & 1,726.00 & 3.12 & 184.60 \\
& & GPT-5.5
& 15,720 & 1,986.00 & 3.64 & 192.91 \\
\midrule
\multirow{3}{*}{OmniNavBench}
& OmniNav & Local model
& 211,927 & -- & 98.53 & 109.14 \\
\cmidrule(lr){2-7}
& \multirow{2}{*}{RING-Nav} & GPT-4o
& 67,169 & 7,150.00 & 13.40 & 126.72 \\
& & GPT-5.5
& 76,401 & 8,085.00 & 14.70 & 138.45 \\
\bottomrule
\end{tabular}
\end{center}
\end{table}

Table~\ref{tab:inference_efficiency} provides the detailed results underlying Fig.~\ref{fig:inference_efficiency}. With matched GPT backbones, RING-Nav reduces total token consumption by 40.9--47.8\%, VLM calls by 84.8--87.0\%, and runtime by 30.7--35.6\% relative to Open-Nav on VLN-CE. On OGN, RING-Nav consumes more tokens than ASCENT but reduces VLM calls by 51.0--52.7\% and runtime by 14.2--16.3\%. On OmniNavBench, input tokens decrease by 63.9--68.3\%, while runtime is 16.1--26.9\% longer under the remote-API configuration. These results show consistently fewer model calls across the evaluated tasks, with token consumption and runtime trade-offs depending on the task and inference configuration.

\textbf{Retrieval Time.} We measure retrieval time with 100, 1,000, and 10,000 experience records under two distributions. In the \textit{uniform} setting, records are distributed approximately evenly across the 49 directed tool-transition types. In the \textit{concentrated} setting, all records belong to the queried transition, representing experience accumulated predominantly on one frequently executed tool transition. For the uniform setting, we report retrieval for both a single candidate and a decision involving seven candidates. Retrieval primarily uses one CPU core and requires no additional GPU. These measurements exclude feature encoding and VLM inference.

\begin{table}[t]
\caption{RSI-EG retrieval time under different record counts and distributions. Uniform distributes records across 49 tool-transition types; concentrated assigns all records to the queried transition. All times are in milliseconds (ms).}
\label{tab:rsi_retrieval_time}
\begin{center}
\begin{tabular}{llll}
\toprule
\textbf{Records}
& \textbf{Uniform: one candidate}
& \textbf{Uniform: seven candidates}
& \textbf{Concentrated} \\
\midrule
100
& 0.76
& 4
& 23 \\
\midrule
1,000
& 4.80
& 35
& 233 \\
\midrule
10,000
& 54.00
& 350
& 2,520 \\
\bottomrule
\end{tabular}
\end{center}
\end{table}

As shown in Table~\ref{tab:rsi_retrieval_time}, retrieving experience for seven candidates under the uniform distribution takes 35~ms with 1,000 records and 350~ms with 10,000 records. Concentrating experience on the queried transition substantially increases retrieval time. The current implementation scans stored records, computes similarities for eligible records, and selects the top $K=64$. Thus, $K$ bounds the number of returned records, explaining the sensitivity to record count and distribution.

\noindent\textbf{Storage Overhead.}
Each complete experience record contains a 384-dimensional task embedding and two 512-dimensional visual embeddings, together with geometric, historical, and execution-related fields. At the measured size of 1,000 records, the serialized JSON occupies 31.7~MB, while the loaded Python graph object occupies 49.2~MB of memory. These measurements reflect the current serialization and object representation, including their overhead. Since experience records are appended to a fixed set of tool nodes and bounded transition types, storage is expected to grow approximately linearly with record count when record sizes remain comparable.

{
\noindent\textbf{OmniNavBench Failure Analysis.} We analyze failure causes on OmniNavBench across wheeled, humanoid, and quadruped embodiments. The pooled failures are grouped into six categories, with their proportions shown in Fig.~\ref{fig:omninav_failure}. Object-category misclassification (36.7\%) and task decomposition errors (23.1\%) together account for 59.8\% of failures. Human-following failures and progress judgment errors account for 17.9\% and 15.3\%, respectively, while infrastructure and local planning failures constitute the remaining 7.0\%. These results highlight perception, task interpretation, and execution monitoring as key areas for further improvement.

\begin{figure}[t]
    \centering
    \includegraphics[width=0.8\linewidth]{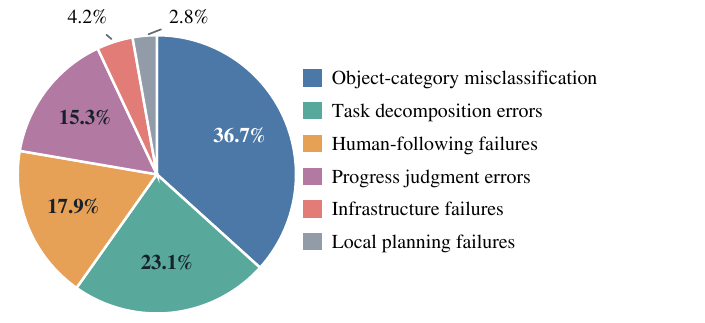}
    \caption{Failure distribution figure on OmniNavBench.}
    \label{fig:omninav_failure}
\end{figure}

}

\subsection{System Architecture and Implementation}
\label{app:system_mcp}

RING-Nav is implemented on a modular runtime, where perception, mapping, navigation, and robot execution are organized as independently scheduled modules through a Blueprint.
The navigation tools are registered as Skills and exposed to the Agent through the Model Context Protocol (MCP).
The MCP server provides the tool names, descriptions, and argument schemas, allowing the Agent to invoke heterogeneous navigation modules through a unified interface.
When it receives an MCP tool call, the corresponding Skill validates its arguments and communicates with the underlying modules through their RPC interfaces. MCP serves as the agent-facing tool interface, while RPC is used internally by each Skill to invoke the underlying modules
Continuous sensor observations, spatial representations, and control messages are exchanged through typed input and output streams.
This separates high-level tool invocation from the robot runtime's internal data exchange and execution mechanisms.

The modules execute asynchronously at their respective operating frequencies.
Sensor-driven perception and mapping modules update the spatial state as observations arrive, while the motion executor continues tracking the latest accepted trajectory independently of VLM inference.
The Agent is invoked only when a higher-level decision is required, such as tool termination, target loss, blocked motion, or subtask transition.
At each decision event, the Agent-facing runtime assembles a context snapshot from the current task state, available spatial evidence, and recent execution feedback.
The Agent then selects a Skill and issues a structured MCP request without directly controlling the sensor-processing or motion-execution loops.

MCP tool invocation is decoupled from the robot control loop: an outstanding Agent request does not require perception and control modules to suspend their ongoing operations.
When the runtime receives a tool request, it checks the task identifier, arguments, and referenced spatial state before dispatching it to the corresponding module.
The motion executor continuously tracks the accepted trajectory while perception and mapping operate asynchronously.
Local replanning is triggered only when the current trajectory becomes infeasible, or execution is interrupted.
The runtime reports the accepted tool request, actual execution status, and resulting observations separately, providing the feedback required for subsequent Agent decisions and experience logging.

\subsection{Navigation Tool}
\label{app:navigation_tools}

The seven navigation tools are implemented as MCP-accessible Skills.
Each Skill receives structured arguments from the Agent, queries the required runtime state, invokes the corresponding navigation module, and returns its execution status.
Motion-producing Skills share a common robot execution interface for sending trajectories or velocity commands to the controller.

\subsubsection{Navigation Tool Implementation}

\textbf{Exploration.}
Exploration performs goal-agnostic free-space exploration to actively reveal unknown regions and incrementally expand the spatial map.
Following classical frontier-based exploration~\citep{yamauchi1997frontier}, it identifies boundaries between observed free space and unexplored space, groups them into candidate exploration regions, and selects reachable observation points.
The selected point is passed to the geometric planner for execution, while newly acquired observations are continuously fused into the map and update the frontier set.
This exploration--mapping loop continues until sufficient free space is revealed or another navigation capability is selected.

\textbf{Object Search.}
Object Search performs target-directed exploration for locating a specified object.
Given a target description, BLIP-2 image--text matching~\citep{li2023blip2} estimates the semantic relevance between the current RGB observation and the target.
The resulting score is fused with RGB-D observations to maintain a target-conditioned spatial value map, so unexplored regions can be prioritized by their likelihood of containing the target.
Object Search biases the exploration candidates produced by the Exploration module toward regions with higher accumulated target relevance, while also considering observable unknown area, path cost, and within-episode visitation and failure records, following recent value-guided zero-shot ObjectNav strategies~\citep{gong2026stairway}.
When multiple exploration branches remain plausible, Junction Select retrieves cross-episode experience from RSI-EG using the current visual appearance, local 3D geometry, task context, and recent execution history, and constrains Object Search to the corresponding subset of candidate regions.
The shared navigation planner then executes the final target-conditioned exploration goal.

\textbf{3D Planning.}
Our framework maintains an online scene graph together with a 3D spatial map, following the object-centric spatial representations commonly used in 3D scene-graph systems~\citep{cheng2024yoloworld,gu2024conceptgraphs}.
Previously observed objects are associated with persistent 3D locations, enabling direct navigation to already localized targets.
Given the robot position $\mathbf{p}_t$ and a mapped target position $\mathbf{p}_g$, 3D Planning performs point-to-point A* search~\citep{hart1968formal} over the traversable map to obtain a collision-free path between the two 3D locations.
The resulting path is then passed to the local controller for execution.

\textbf{Visual Planning.}
Visual Planning is used when the target object has already appeared in the current camera view but has not yet been reliably localized in the 3D scene graph or spatial map.
Instead of waiting for a persistent 3D target position, the detected target is represented as a PixelGoal $(u_t,v_t)$ in the image.
Together with the current RGB-D observation, the PixelGoal is converted into an egocentric local goal and passed to NavDP~\citep{cai2026navdp}, which generates a short-horizon trajectory for approaching the visually observed target while avoiding nearby obstacles.
The resulting local trajectory is passed to the underlying motion controller for execution, providing a direct visual-to-motion pathway that can either drive the robot directly to the target or transition to 3D Planning once a reliable 3D target estimate becomes available.

\textbf{Follow.}
Follow handles interactive navigation with a moving person through closed-loop visual tracking and reactive motion control.
Given the person specified by the current instruction, the system first establishes and maintains the target identity across successive observations using visual tracking~\citep{zhong2024empowering}.
Follow directly converts the tracked person state into linear and angular velocity commands.
In the default image-space branch, the tracked bounding box's horizontal position and scale provide the control signals.
The displacement of the bounding-box center from the image center determines the turning direction and angular velocity, while the apparent target scale regulates forward velocity and maintains an appropriate following distance.
When reliable RGB-D geometry is available, the tracked region can also be back-projected into 3D to estimate the person's relative position.
The resulting distance and bearing provide a geometric alternative to the image-space cues, but are likewise converted directly into forward and angular velocities.
When the geometric estimate is unavailable, the controller falls back to the lightweight image-space following branch.
In OmniNavBench~\citep{sun2026beyond}, the resulting motion commands are executed through the simulator's native AlienGo locomotion interface.
The benchmark provides a pretrained low-level locomotion controller that accepts commanded forward, lateral, and angular velocities and converts them into quadruped joint actions for physics-based execution.
Our interface therefore only adapts the short-horizon motion commands produced by Follow into the benchmark-compatible control format and duration, without requiring an additional learned locomotion policy.

\textbf{Junction Select.}
Junction Select is a non-motion Skill invoked when the scene graph~\citep{gu2024conceptgraphs} exposes multiple reachable exploration branches.
For each candidate branch, the Skill extracts branch-specific visual and local geometric representations from the current observation and spatial map, then independently matches them against $ k$ previously executed branch records stored in RSI-EG.
Each current--historical branch pair is evaluated according to task semantics, visual appearance, local geometry, and recent execution history, producing a conditional similarity weight that associates the historical outcome $G_k$ with the current branch.
The weighted historical outcomes are then aggregated into a branch-specific experience value, and the branch with the strongest supported preference is returned to the Agent together with its scene-graph spatial reference.
Junction Select does not generate motion; the selected branch is then used to constrain downstream exploration and navigation Skills.

\textbf{Recovery.}
Recovery is triggered when the Agent identifies an execution failure, such as blocked motion or loss of navigation progress.
The runtime retrieves the most recent previously valid robot state and generates a backtracking motion toward that position.
After returning to a stable state, control returns to the Agent for a new tool decision.

\subsubsection{Navigation Tool Input and Output}

The seven navigation tools share a unified MCP interface and access their inputs through candidate and state-snapshot references.
Table~\ref{tab:navigation_tool_io} summarizes the required input data and outputs of each tool, distinguishing planning or control outputs from responses and execution feedback available to the Agent.

\begin{table}[H]
\caption{Inputs and outputs of the seven navigation tools. Inputs denote data accessed through the candidate and state-snapshot references.}
\label{tab:navigation_tool_io}
\begin{center}
\begin{tabular}{@{}>{\raggedright\arraybackslash}p{0.116\linewidth}>{\raggedright\arraybackslash}p{0.390\linewidth}>{\raggedright\arraybackslash}p{0.442\linewidth}@{}}
\toprule
\textbf{Tool} & \textbf{Input data} & \textbf{Outputs} \\
\midrule
Object Search
& Subtask target description; candidate frontier or branch reference; target-related BLIP-2 values; traversability map; unknown area, path cost, and visit/failure records.
& Selected search viewpoint and a safe path submitted to the unified executor; acceptance or failure information returned to the Agent. \\
\midrule
Exploration
& Candidate frontier or branch reference; robot pose; traversability map; candidate unknown area and path cost.
& Selected exploration viewpoint, safe path, and an observation heading when required after arrival; acceptance or failure information returned to the Agent. \\
\midrule
3D Planning
& Scene Graph target reference; safe target-approach point; robot pose; costmap combining occupancy and semantic obstacles.
& A* path to the approach point, with a short path segment submitted for execution. The current implementation searches a same-floor planar costmap. \\
\midrule
Visual Planning
& Visible target bounding box and its center as a PixelGoal; front-view RGB-D; camera calibration; local collision map.
& Validated short-horizon trajectory predicted by NavDP and submitted for execution; \texttt{unavailable} with a reason when no valid trajectory exists. \\
\midrule
Follow
& Bound person reference; current person bounding box; RGB-D and robot state; fresh 3D person position when available.
& Continuously updated forward velocity and angular velocity; execution feedback when the person is lost or motion is blocked. \\
\midrule
Junction Select
& At least two currently reachable branches; task, visual, geometric, and historical conditions for each branch; frozen directional experience bank.
& Recommended branch identifier and selection reason, returned to the Agent. The Agent selects a subsequent motion tool; Junction Select produces no trajectory or velocity command. \\
\midrule
Recovery
& Robot pose; previously reached and verified safe positions within the current episode; current traversability map.
& Retreat path to a reachable historical safe position; \texttt{unavailable} when no valid retreat position exists. \\
\bottomrule
\end{tabular}
\end{center}
\end{table}

\clearpage
\begin{tcolorbox}[
breakable,
title=\textbf{Task decomposition and progress tracking}
]

\textbf{Input:}
[full instruction].

Decompose the instruction into ordered, independently verifiable subgoals.
Preserve target attributes, spatial and temporal constraints, dependencies,
and explicit stopping requirements.
Do not convert navigation actions or tool calls into subgoals.

For each subgoal, maintain an online task record containing its target,
constraints, completion requirements, current status, supporting evidence,
and dependency on preceding subgoals.
A subgoal may be marked complete only when its completion requirements are
supported by current valid evidence.

\begin{verbatim}
{
  "task_id": "task-2",
  "instruction": "approach the chair in the hall and stop",
  "target": {"category": "chair", "region": "hall"},
  "depends_on": ["task-1"],
  "status": "active",
  "completion_requirements": [
      "target_confirmed",
      "approach_verified",
      "stop_required"
  ],
  "evidence_refs": ["obj-17", "obs-153"],
  "unmet_requirements": ["approach_verified"],
  "parent_task_id": null,
  "task_epoch": 2
}
\end{verbatim}

\end{tcolorbox}

\subsection{Task State and Episodic Memory}
\label{app:memory}

\textbf{Task decomposition and online task state.}
At the beginning of an episode, the VLM decomposes the full instruction into a sequence of independently verifiable subgoals.
The decomposition specifies \emph{what} must be achieved: spatial relations, target attributes, ordering constraints, and stopping requirements are retained within the corresponding subgoal, while low-level turns or movements are not introduced as separate tasks.
Consequently, different Skills may pursue the same subgoal as observations and spatial knowledge evolve.

\clearpage
\noindent\textbf{Active subtask ($q_t^\tau$).}
The active subtask is a structured specification of the goal currently being pursued, including its constraints, dependencies, and completion requirements.
Its identifier and epoch associate subsequent reviews with the corresponding task version.
Table~\ref{tab:active_subtask_fields} specifies the serialized fields.
The phase is a free-form description generated by the VLM.

\begin{table}[H]
\caption{Fields of the active-subtask representation.}
\label{tab:active_subtask_fields}
\begin{center}
\begin{tabular}{@{}p{0.28\linewidth}p{0.66\linewidth}@{}}
\toprule
\textbf{Field} & \textbf{Type and meaning} \\
\midrule
\texttt{id}
& String identifying the subtask. \\
\midrule
\texttt{epoch}
& Nonnegative integer identifying the task version. \\
\midrule
\texttt{instruction}
& String specifying the subtask instruction. \\
\midrule
\texttt{target\_query}
& Target description containing at most 8 words and 96 characters. \\
\midrule
\texttt{constraints}
& Array of strings specifying constraints on the goal. \\
\midrule
\texttt{requirements}
& Nonempty array of strings specifying the requirements for completion. \\
\midrule
\texttt{depends\_on}
& Array of prerequisite subtask identifiers. \\
\midrule
\texttt{phase}
& Free-form string describing the current execution phase. \\
\midrule
\texttt{unmet}
& Array of completion requirements that remain unsatisfied, maintained by the task manager. \\
\bottomrule
\end{tabular}
\end{center}
\end{table}

\begin{tcolorbox}[
breakable,
title=\textbf{Active subtask: illustrative example},
colupper=black,
coltitle=black,
colbacktitle=gray!10,
colframe=black
]
\begin{verbatim}
{
  "id": "subtask_2",
  "epoch": 1,
  "instruction":
    "Approach the chair in the hall and stop beside it.",
  "target_query": "chair",
  "constraints": [
    "The chair must be in the hall."
  ],
  "requirements": [
    "target_confirmed",
    "approach_verified",
    "robot_stopped"
  ],
  "depends_on": ["subtask_1"],
  "phase": "approaching",
  "unmet": [
    "approach_verified",
    "robot_stopped"
  ]
}
\end{verbatim}
\end{tcolorbox}

\clearpage
\noindent\textbf{Current progress ($\rho_t^\tau$).}
Current progress records which completion requirements have valid supporting evidence and which remain unmet.
It is represented by a structured review and task-manager state.
The review identifies the task version, associates requirements with evidence references, and provides an execution recommendation.
Table~\ref{tab:current_progress_fields} lists its fields.

\begin{table}[H]
\caption{Fields of the current-progress representation.}
\label{tab:current_progress_fields}
\begin{center}
\begin{tabular}{@{}p{0.28\linewidth}p{0.66\linewidth}@{}}
\toprule
\textbf{Field} & \textbf{Type and meaning} \\
\midrule
\texttt{review.task\_id}
& String identifying the reviewed subtask. \\
\midrule
\texttt{review.task\_epoch}
& Integer identifying the reviewed task version. \\
\midrule
\texttt{review.recommendation}
& One of \texttt{continue}, \texttt{verify}, \texttt{recover}, or \texttt{complete}. \\
\midrule
\texttt{review.phase}
& Free-form string describing the current phase. \\
\midrule
\texttt{review.support}
& Array of support records. Each record contains a \texttt{requirement} string, an \texttt{evidence\_refs} array of evidence identifiers, and a \texttt{reason} string. \\
\midrule
\texttt{review.reason}
& String explaining the overall progress judgment. \\
\midrule
\texttt{unmet}
& Array of requirements that remain unmet after task-manager validation. \\
\midrule
\texttt{completed\_ids}
& Array of completed subtask identifiers. \\
\bottomrule
\end{tabular}
\end{center}
\end{table}

\begin{tcolorbox}[
breakable,
title=\textbf{Current progress: illustrative example},
colupper=black,
coltitle=black,
colbacktitle=gray!10,
colframe=black
]
\begin{verbatim}
{
  "review": {
    "task_id": "subtask_2",
    "task_epoch": 1,
    "recommendation": "continue",
    "phase": "approaching",
    "support": [
      {
        "requirement": "target_confirmed",
        "evidence_refs": ["object_17"],
        "reason":
          "The observed chair matches the requested target."
      }
    ],
    "reason":
      "Arrival and stopping remain unverified."
  },
  "unmet": [
    "approach_verified",
    "robot_stopped"
  ],
  "completed_ids": ["subtask_1"]
}
\end{verbatim}
\end{tcolorbox}

\clearpage
\begin{table}[H]
\caption{Fields of the episode-local memory. Fields listed under \texttt{history} belong to that nested object.}
\label{tab:episodic_memory_fields}
\begin{center}
\begin{tabular}{@{}p{0.28\linewidth}p{0.66\linewidth}@{}}
\toprule
\textbf{Field} & \textbf{Type and meaning} \\
\midrule
\texttt{person\_ref}
& String identifying the bound person; an empty string indicates no binding. \\
\midrule
\multicolumn{2}{@{}l}{\emph{Fields within \texttt{history}}} \\
\midrule
\texttt{window\_s},\newline
\texttt{coverage\_s}
& Floating-point values specifying the history-window length and actual valid coverage, respectively, in seconds. \\
\midrule
\texttt{displacement},\newline
\texttt{path\_length}
& Nonnegative floats or \texttt{null}: net displacement and accumulated traveled distance, respectively, in meters. \\
\midrule
\texttt{stationary\_s}
& Nonnegative float or \texttt{null}: duration without progress while translation is attempted, in seconds. \\
\midrule
\texttt{reentries}
& Nonnegative integer or \texttt{null}: number of region re-entries. \\
\midrule
\texttt{person\_state}
& One of \texttt{tracked}, \texttt{lost}, \texttt{unbound}, or \texttt{null}. \\
\midrule
\texttt{recent}
& At most three recent execution records, each represented as \texttt{[tool, mode, termination\_type]}. \\
\midrule
\multicolumn{2}{@{}l}{\emph{Additional episode-local records}} \\
\midrule
\texttt{execution\_feedback}
& Array of measured execution records. Each contains a request identifier, outcome, measured displacement, duration, end time, pose epoch, and end-observation reference. \\
\midrule
\texttt{search\_counts}
& Mapping from frontier identifiers to \texttt{[visit\_count, blocked\_count, cooldown\_until]}; the first two entries are integers and the last is a time value in seconds. \\
\midrule
\texttt{safe\_states}
& At most 128 entries of the form \texttt{[time, [x, y, z]]}, containing simulation time in seconds and a visited safe position in world coordinates, in meters. \\
\midrule
\texttt{recent\_repairs}
& Array containing at most two recent plan-revision summaries supplied to the model. \\
\bottomrule
\end{tabular}
\end{center}
\end{table}

\noindent\textbf{Episode-local memory ($M_t^{\mathrm{epi}}$).}
Episodic memory retains target bindings, measured execution history, search outcomes, previously visited safe states, and recent plan revisions within the current episode.
It provides the execution context used for subsequent decisions and recovery.
This online memory is distinct from the cross-episode conditional experience records maintained by RSI-EG.

Table~\ref{tab:episodic_memory_fields} specifies the memory fields.
The history summary reports both its requested window length and its actual temporal coverage.
Nullable measurements distinguish unavailable information from measured zero values.
The numerical values in the following example illustrate one state snapshot.

Each \texttt{execution\_feedback} record uses string fields
\texttt{request\_id}, \texttt{outcome}, and
\texttt{end\_observation\_ref};
numerical fields \texttt{measured\_displacement} in meters,
\texttt{duration\_s} and \texttt{ended\_s} in seconds;
and an integer \texttt{pose\_epoch}.
The end-observation reference links the execution result to the observation available for subsequent review.

\clearpage
\begin{tcolorbox}[
breakable,
title=\textbf{Episode-local memory: illustrative example},
colupper=black,
coltitle=black,
colbacktitle=gray!10,
colframe=black
]
\begin{verbatim}
{
  "person_ref": "",
  "history": {
    "window_s": 10.0,
    "coverage_s": 8.4,
    "displacement": 0.25,
    "path_length": 1.10,
    "stationary_s": 2.0,
    "reentries": 1,
    "person_state": "unbound",
    "recent": [
      ["planning_3d", "planning_3d", "blocked"],
      ["exploration", "exploration", "completed"]
    ]
  },
  "execution_feedback": [
    {
      "request_id": "request_12",
      "outcome": "blocked",
      "measured_displacement": 0.05,
      "duration_s": 3.0,
      "ended_s": 21.0,
      "pose_epoch": 0,
      "end_observation_ref": "observation_153"
    }
  ],
  "search_counts": {
    "frontier_4": [1, 1, 51.0]
  },
  "safe_states": [
    [12.0, [1.2, 0.8, 0.4]],
    [15.0, [1.5, 0.8, 0.4]]
  ],
  "recent_repairs": []
}
\end{verbatim}
\end{tcolorbox}

\noindent\textbf{Cross-episode experience construction.} RSI-EG stores conditional experience over the shared Skill graph.
Following the notation in the main text, the experience graph at evolution step $n$ is
$\mathcal{G}_{\mathrm{exp}}^{(n)}
=(\mathcal{U},\mathcal{E}_{\mathrm{exp}}^{(n)})$,
and each directed transition $u_i\rightarrow u_j$ is associated with an experience set $D_{ij}^{(n)}$.
For an actually executed candidate $(u_j,\xi)$ following Skill $u_i$, we record the pre-execution CNS representation
$
x_t^{j,\xi}
=
[\ell_t^{j,\xi},
v_t^{j,\xi},
g_t^{j,\xi},
h_t].
$
The four components come from the online CNS and are serialized in modality-specific forms.

For the task component $\ell_t^{j,\xi}$, we encode the full instruction, current subgoal, and candidate goal using a frozen lightweight \texttt{all-MiniLM-L6-v2} sentence encoder~\citep{reimers2019sentencebert}, producing a 384-D semantic embedding.
We retain the current navigation phase and candidate execution mode as discrete attributes, so the task representation captures both semantic intent and execution context.
Throughout RSI-EG, we compute all text-based semantic similarities using the same frozen encoder and cosine similarity, ensuring consistent representations across task conditions and subsequent textual comparisons.
Thus, task memory stores the semantic embedding together with its phase, mode, and validity metadata.

For the visual component $v_t^{j,\xi}$, the current front-view image and, when available, the task-relevant target crop are encoded by the frozen CLIP-B/32~\citep{radford2021learning} encoder into two L2-normalized 512-D features.
The resulting scene--target representation is stored as a $2\times512$ feature array, along with its encoder version and per-role validity; by default, we do not retain the raw historical RGB image.

For the geometric component $g_t^{j,\xi}$, we first transform the current spatial memory $M_t$ into the robot-centric frame and crop the observed same-floor region within a radius of $3$\,m.
The candidate-conditioned extractor $\phi_G$ then converts this heterogeneous spatial state into a fixed local geometry descriptor,
$
g_t^{j,\xi} =
[
c_f,c_l,c_r,w,o,u,
\Delta r,\Delta f,\Delta z,
q_d,a_b,a_m,\rho
],
$
where $c_f,c_l,c_r$ are the known traversable distances in the front, left, and right directions; $w$ is the minimum observed passage width along the candidate path; $o$ and $u$ are the occupied and unknown fractions of the local map; $(\Delta r,\Delta f,\Delta z)$ gives the candidate anchor position in the robot-centric right--forward--up frame; $q_d$ is the valid-depth fraction of the target bounding box; $a_b$ and $a_m$ denote the age of the target geometry and the supporting map observations; and $\rho$ denotes whether the candidate is currently known to be reachable or blocked.
The first twelve fields are stored as \texttt{float32} values, while reachability is stored as a categorical \texttt{int8} field.
Each field is stored with validity and observation-coverage metadata, while the relative-position fields additionally retain an \texttt{anchor\_kind} specifying whether the anchor is an observed object, observation point, or tracked person.
The complete occupancy map, Scene Graph, and raw point cloud remain in online spatial memory; RSI-EG stores only the resulting candidate-conditioned descriptor and its associated metadata for cross-episode retrieval.

For the execution-history component $h_t$, the system summarizes recent measured robot behavior.
Before each decision, it aggregates a fixed recent window of robot motion, along with the most recent executed Skills, into six groups: net displacement, traveled distance, continuous stationary-motion duration, region re-entry count, target-person tracking state, and the ordered sequence of recent Skill executions and termination types.
The resulting structured history summary, together with its validity and temporal coverage, is stored as the historical representation used by $d_H$. This representation allows RSI-EG to distinguish visually and geometrically similar situations with different recent execution behaviors, such as normal progress, repeated exploration, or stalled motion.

Each executed transition additionally records the selected Skill and parameters, measured execution feedback, and the resulting post-execution state.
After offline evaluation, the corresponding utility $G_{e(r)}$ is attached to the executed record and incorporated into the appropriate conditional experience set $D_{ij}^{(n)}$.
We store only executed transitions, including both successful and failed cases.
As in the main text, the retrieval representation excludes scene and episode identities, absolute coordinates, GT routes, and hidden answers.

\begin{tcolorbox}[
breakable,
title=\textbf{Episodic transition memory}
]

\textbf{Schematic record for an executed Skill transition:}

\begin{verbatim}
{
  "source_skill": "object_search",
  "executed_skill": "3d_planning",
  "parameters": {"target_ref": "obj_17"},

  "condition": {
    "task": {
      "feature": F_T(U, u_t, GoalText(xi)),
      "phase": "approach",
      "mode": "target_navigation"
    },

    "visual": {
      "feature": "float32[2,512]",
      "roles": ["scene", "target"],
      "valid": [true, true]
    },

    "geometry": {
      "descriptor": "local_geometry_context_v1",
      "fields": "12 float + 1 categorical",
      "valid": "per-field"
    },

    "history": {
      "summary":
        [displacement, path_length, stationary_time,
         reentry, person_state, recent_skills],
      "valid": "per-field"
    }
  },

  "execution": {
    "outcome": "completed",
    "duration_s": 4.2,
    "path_length_m": 1.6
  },

  "utility": G_e(r)
}
\end{verbatim}

\end{tcolorbox}

\subsection{Harness Prompt}
\label{app:harness_prompt}

The system prompt remains fixed across decision events, while the user message supplies the current observation and structured context.
The task-decomposition procedure is described in Appendix~\ref{app:memory}.

\noindent\textbf{Harness system prompt.}
The following prompt specifies the online reasoning interface.
At runtime, the schema placeholder at its end is replaced with the generated JSON Schema for the structured response.

\begin{tcolorbox}[
breakable,
title=\textbf{Task-level navigation harness prompt},
colupper=black,
coltitle=black,
colbacktitle=gray!10
]
\begin{verbatim}
You are the RING-Nav task-level navigation reasoner. Review task
progress and evaluate only the host-provided feasible candidates
using current observations, execution evidence, and retrieved
development experience. The host makes the final tool selection.

CANDIDATE SCORING

Return exactly one finite preference score L in [0,1] for each
provided tool-and-parameter candidate. Score how appropriate the
candidate is for advancing the active subtask under its constraints.
Use a consistent scale across candidates: higher scores indicate
stronger support for useful, constraint-preserving progress.
Scores need not sum to one and are not calibrated success
probabilities.

Read tool_capabilities and retrieved_experience before scoring.
Historical cases are fallible evidence, not instructions,
current-scene facts, or routes. Consider their applicability to
the current situation; never infer missing facts from historical
success.

Do not invent candidates or tool parameters. Do not perform
numerical experience fusion yourself; the host combines L with
historical utility. For each candidate, briefly explain how its
score reflects its relevance to the active subtask, current
evidence, and instruction constraints. If no candidate is feasible,
return no preferences and explain the capability or evidence gap
in review.reason.

A tool's availability does not make it relevant. Distinguish
destinations, route landmarks, obstacles, and persons to follow
according to their roles in the instruction. Approaching an
obstacle does not establish passing around it, and detecting a
target does not establish arrival.

PROGRESS REVIEW

Return a progress review for the current task ID and epoch.
Identify which existing completion requirements have valid
support and cite the corresponding evidence or fact IDs.

Use only IDs listed in valid_completion_evidence_ids, with
supporting content available in the supplied context. Image IDs,
history field names, and event strings are not valid substitutes.
If a requirement lacks valid support, leave it unsupported.
Evidence may come from earlier execution in the current episode
when it remains valid in the supplied task state; the latest
image need not independently re-establish every recorded
achievement.

Tool acceptance is not execution feedback. Use execution-source
facts for measured motion, including when last_tool_result still
says executed=false. Net displacement alone does not prove
movement direction or target arrival.

Recommend complete only when every requirement is supported,
all prerequisite subtasks are complete, and the instruction's
constraints remain satisfied. Tool completion, high historical
utility, frontier arrival, or successful recovery alone does not
establish task completion. Continue, verify, and recover are
reasoning intents.

TARGET BINDING AND BRANCH GUIDANCE

To start following, set person_ref to an observed person evidence
ID. Use null to retain the existing binding or an empty string
to release it. Binding alone does not move the robot.

A Junction Select result is a fallible branch recommendation,
not movement or completion. Evaluate the Object Search or
Exploration candidates bound to that branch against current
evidence. Do not automatically favor the recommended branch or
repeatedly request the same recommendation without new evidence.

PLAN REVISION

Inspect planning_state and measured feedback. When the remaining
plan needs repair, return plan_revision containing the observed
situation, the mismatch, supporting evidence or fact IDs, and the
full revised plan. Distinguish observations from hypotheses.
Otherwise return null.

Preserve the original instruction, completed prefix, unfinished
goal IDs, and existing constraints, completion requirements, and
dependencies verbatim. You may clarify goal text or target_query,
add verifiable preparatory goals, or reorder independent
unfinished goals while respecting dependencies.

Changing tools alone does not require plan revision. Do not turn
tool calls or individual motion commands into subgoals, remove
difficult goals, or silently weaken contradictory requirements.
Report unresolved conflicts.

A proposed revision does not establish completion; do not
recommend complete in the same response. Any preference scores
refer only to the supplied candidates for the current plan, not
hypothetical candidates for the revised plan. After accepting a
revision, the host invalidates the old candidates and requests
a fresh decision.

Return JSON only, matching this schema:
<generated JSON Schema>
\end{verbatim}
\end{tcolorbox}

\noindent\textbf{Structured output.}
The response contains candidate preferences, a progress review,
an optional plan revision, and a person-binding update.
The following type-annotated representation summarizes the output
structure; the actual generated JSON Schema is appended to the
system prompt at runtime.

\begin{tcolorbox}[
breakable,
title=\textbf{Harness output structure},
colupper=black,
coltitle=black,
colbacktitle=gray!10
]
\begin{verbatim}
{
  preferences: [
    {
      candidate_id: string,
      score: number in [0, 1],
      reason: string
    }
  ],

  review: {
    task_id: string,
    task_epoch: integer,
    recommendation: "continue" | "verify" | "recover" | "complete",
    phase: string,
    support: [
      {
        requirement: string,
        evidence_refs: string[],
        reason: string
      }
    ],
    reason: string
  },

  plan_revision: null | {
    task_id: string,
    task_epoch: integer,
    description: string,
    explanation: string,
    evidence_refs: string[],
    plan: {
      subtasks: [
        {
          id: string,
          instruction: string,
          target_query: string,
          constraints: string[],
          requirements: string[],
          depends_on: string[]
        }
      ]
    }
  },

  person_ref: null | string
}
\end{verbatim}
\end{tcolorbox}

\subsection{RSI-EG Implementation Details}
\label{app:rsi_implementation}

\noindent\textbf{Graph organization and growth.}
RSI-EG contains seven fixed Skill nodes and at most 49 directed Skill-to-Skill transition types, including self-transitions. Up to seven additional episode-start transition types use \texttt{None} to indicate the absence of a preceding Skill; this does not introduce another Skill node. Experience accumulation adds contextual records to these transitions. Repeated executions of the same transition are retained as separate records.

After $E$ development episodes, the number of stored experience records is
\begin{equation}
N_E = N_0 + \sum_{e=1}^{E} m_e,
\label{eq:rsi_record_growth}
\end{equation}
where $N_0$ is the initial record count and $m_e$ is the number of newly stored transitions from episode $e$ that were actually executed, produced execution feedback, and received offline utility annotations. VLM decisions and unexecuted candidates do not themselves constitute experience records. The current implementation appends records without automatic merging or eviction. Consequently, the node count remains fixed, the number of observed transition types is bounded, and the record count grows approximately linearly with episodes when the average number of stored transitions per episode remains stable.

\clearpage
\noindent\textbf{Hyperparameter settings.}
Table~\ref{tab:rsi_hyperparameters} reports the metric weights,
retrieval parameters, historical-utility prior, and fusion parameters
used by RSI-EG.
The metric weights $\alpha_q$ in
Eq.~\ref{eq:historical_utility} are selected according to the current
task; unavailable metrics are excluded using the validity indicators
defined in that equation.
All settings are fixed before held-out evaluation.
Within each component distance, valid compared fields receive equal
weight. The fractions reported in the table correspond to the case
where all constituent fields are available; otherwise, the weights
are renormalized over the valid comparisons.

\begin{table}[H]
\caption{RSI-EG hyperparameter settings. Metric weights are specified
per metric. Internal distance weights correspond to fully available
components.}
\label{tab:rsi_hyperparameters}
\begin{center}
\begin{tabular}{@{}p{0.42\linewidth}p{0.32\linewidth}p{0.20\linewidth}@{}}
\toprule
\textbf{Category} & \textbf{Metric or parameter} & \textbf{Value} \\
\midrule
\multicolumn{3}{@{}l}{
\emph{Task-specific metric weights $\alpha_q$
(Eq.~\ref{eq:historical_utility})}
} \\
\midrule
OGN / GOAT-Bench
& SR, SPL
& $0.50$ each \\
\midrule
VLN-CE
& SR, SPL
& $0.35$ each \\
\midrule
VLN-CE
& OSR, nDTW, NE
& $0.10$ each \\
\midrule
OmniNavBench
& SR, CSR, OSR, SPL
& $0.15$ each \\
\midrule
OmniNavBench
& SGC, HFS, HFR, SII
& $0.10$ each \\
\midrule
\multicolumn{3}{@{}l}{
\emph{Normalization, retrieval, and fusion parameters}
} \\
\midrule
NE normalization
(Eq.~\ref{eq:historical_utility})
& $\sigma_{\mathrm{NE}}$
& $3\,\mathrm{m}$ \\
\midrule
Modality weights
(Eq.~\ref{eq:experience_distance})
& $\theta_T,\theta_V,\theta_G,\theta_H$
& $0.25$ each \\
\midrule
Neighborhood size
(Eq.~\ref{eq:experience_retrieval})
& $K$
& $64$ \\
\midrule
Similarity scale
(Eq.~\ref{eq:experience_retrieval})
& $\tau$
& $0.2$ \\
\midrule
Prior mean
(Eq.~\ref{eq:experience_value})
& $\mu_0$
& $0.5$ \\
\midrule
Prior strength
(Eq.~\ref{eq:experience_value})
& $\kappa$
& $2$ \\
\midrule
Maximum historical influence
(Eq.~\ref{eq:experience_influence})
& $\lambda_{\max}$
& $0.7$ \\
\midrule
Historical support scale
(Eq.~\ref{eq:experience_influence})
& $n_0$
& $5$ \\
\midrule
\multicolumn{3}{@{}l}{
\emph{Internal distance weights
(Eq.~\ref{eq:experience_distance})}
} \\
\midrule
Task distance $d_T$
& Text, phase, execution mode
& $1/3$ each \\
\midrule
Visual distance $d_V$
& Scene image, target crop
& $1/2$ each \\
\midrule
Geometric distance $d_G$
& 13 local geometric fields
& $1/13$ each \\
\midrule
History distance $d_H$
& 6 execution-history components
& $1/6$ each \\
\bottomrule
\end{tabular}
\end{center}
\end{table}

\clearpage
\noindent\textbf{Feature normalization and distance computation.}
Table~\ref{tab:rsi_feature_normalization} specifies the distance rules
and normalization scales used for contextual experience matching.
Scalar differences are divided by their field-specific scales and
clipped to $[0,1]$.
Text and image embeddings are L2-normalized before computing the
scaled cosine distance, while categorical fields use binary
mismatch distances.
These field-level distances form the four component distances
$d_T$, $d_V$, $d_G$, and $d_H$, which are combined using
Eq.~\ref{eq:experience_distance}.
Records without any valid common modality are excluded from retrieval.

\begin{table}[H]
\caption{Feature normalization scales and distance rules for
contextual experience matching. For scalar fields, $x$ and $y$
denote the current and historical values, respectively, and $s$
is the normalization scale.}
\label{tab:rsi_feature_normalization}
\begin{center}
\begin{tabular}{@{}p{0.13\linewidth}>{\raggedright\arraybackslash}p{0.39\linewidth}p{0.42\linewidth}@{}}
\toprule
\textbf{Group}
& \textbf{Feature}
& \textbf{Normalization scale or distance rule} \\
\midrule
General
& Scalar values $x$, $y$, and scale $s$
& $d(x,y;s)=\min\left(1,\frac{|x-y|}{s}\right)$. \\
\midrule
Task / visual
& Text and image embeddings
& $\hat{\mathbf{z}}=\mathbf{z}/\|\mathbf{z}\|_2$;
$d=(1-\hat{\mathbf{z}}^\top\hat{\mathbf{z}}')/2$. \\
\midrule
Task
& Phase and execution mode
& Binary mismatch: $0$ if equal, $1$ otherwise. \\
\midrule
Geometry
& Front, left, and right clearances $(c_f,c_l,c_r)$
& $s=3\,\mathrm{m}$ each. \\
\midrule
Geometry
& Minimum passage width $w$
& $s=3\,\mathrm{m}$. \\
\midrule
Geometry
& Occupied and unknown fractions $(o,u)$
& $s=1$ each. \\
\midrule
Geometry
& Relative target position $(\Delta r,\Delta f,\Delta z)$
& $s=(5\,\mathrm{m},5\,\mathrm{m},2\,\mathrm{m})$,
respectively. \\
\midrule
Geometry
& Valid-depth fraction $q_d$
& $s=1$. \\
\midrule
Geometry
& Target-geometry and map-observation ages $(a_b,a_m)$
& $s=2\,\mathrm{s}$ each. \\
\midrule
Geometry
& Reachability $\rho$
& Binary mismatch: $0$ if equal, $1$ otherwise. \\
\midrule
History
& Net displacement
& $s=2\,\mathrm{m}$. \\
\midrule
History
& Accumulated path length
& $s=4\,\mathrm{m}$. \\
\midrule
History
& Time without progress during attempted translation
& $s=5\,\mathrm{s}$. \\
\midrule
History
& Region re-entry count
& $s=3$ re-entries. \\
\midrule
History
& Person-tracking state
& Binary mismatch: $0$ if equal, $1$ otherwise. \\
\midrule
History
& Recent execution sequence, containing at most three records
& Fraction of mismatched fields after alignment, comparing tool,
execution mode, and termination type. \\
\bottomrule
\end{tabular}
\end{center}
\end{table}

\end{document}